\documentclass[10pt,twocolumn,letterpaper]{article}

\usepackage{cvpr}

\usepackage{array}
\usepackage{booktabs}
\usepackage{colortbl}
\usepackage{makecell}
\usepackage{multirow}
\usepackage{tabularx}
\newcolumntype{Y}{>{\centering\arraybackslash}X}

\definecolor{color3}{RGB}{255, 255, 200}
\definecolor{color2}{RGB}{255, 220, 200}
\definecolor{color1}{RGB}{255, 181, 163}

\newlength{\resultcellinset}
\makeatletter
\newcommand{\rankcell}[2]{%
  \begingroup
  \setlength{\fboxsep}{0pt}%
  \makebox[0pt][c]{%
    \colorbox{#1}{%
      \makebox[\dimexpr\linewidth+2\tabcolsep-2\resultcellinset\relax][c]{%
        \rule[\dimexpr\resultcellinset-\dp\@arstrutbox\relax]
          {0pt}{\dimexpr\ht\@arstrutbox+\dp\@arstrutbox
            +\extrarowheight-2\resultcellinset\relax}%
        #2}}}%
  \endgroup}
\makeatother
\newcommand{\best}[1]{\rankcell{color1}{#1}}
\newcommand{\sbest}[1]{\rankcell{color2}{#1}}
\newcommand{\tbest}[1]{\rankcell{color3}{#1}}
\DeclareRobustCommand{\ranklabel}[2]{%
  \begingroup\setlength{\fboxsep}{0.45pt}%
  \colorbox{#1}{\strut #2}%
  \endgroup}
\usepackage{bm}
\usepackage{caption}
\makeatletter
\providecommand{\captionof}[2]{\def\@captype{#1}\caption{#2}}
\makeatother

\definecolor{cvprblue}{rgb}{0.21,0.49,0.74}
\usepackage[pagebackref,breaklinks,colorlinks,allcolors=cvprblue]{hyperref}

\def\confName{CVPR}
\def\confYear{2027}

\title{4DCVS: Feed-Forward 4D Reconstruction of High-Speed Scenes \\ via Complementary Vision Sensors}

\newcommand{\tsinghuaMark}{\text{\usefont{U}{pzd}{m}{n}\char171}}
\newcommand{\hkustMark}{\text{\usefont{U}{pzd}{m}{n}\char170}}
\newcommand{\xiamenMark}{\text{\usefont{U}{pzd}{m}{n}\char169}}
\newcommand{\primevisionMark}{\text{\usefont{U}{pzd}{m}{n}\char168}}

\author{%
    Xuezhen Wang$^{\hkustMark,\ast}$ \quad Yapeng Meng$^{\tsinghuaMark,\ast}$ \quad Li Ma$^{\hkustMark}$ \quad Yuguo Chen$^{\tsinghuaMark}$ \quad Xiangru Chen$^{\tsinghuaMark}$ \\
    Yihan Lin$^{\xiamenMark}$ \quad Zheyu Yang$^{\primevisionMark}$ \quad Pedro V. Sander$^{\hkustMark,\dagger}$ \quad Rong Zhao$^{\tsinghuaMark,\dagger}$ \\
    $^{\tsinghuaMark}$\,Tsinghua University \qquad $^{\hkustMark}$\,HKUST \qquad $^{\xiamenMark}$\,Xiamen University \qquad $^{\primevisionMark}$\,Primevision%
}

\begin{document}

\twocolumn[{%
\renewcommand\twocolumn[1][]{#1}%
\maketitle
\vspace{-29pt}
\begin{center}
    \centering
    \captionsetup{type=figure}
    \includegraphics[width=\textwidth]{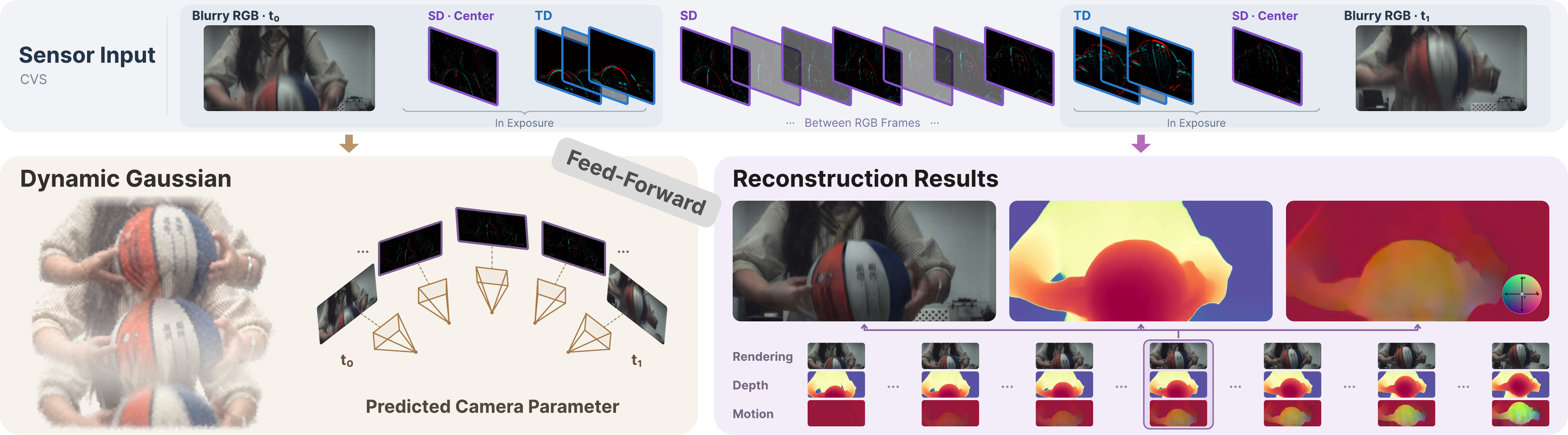}
    \vspace{-17pt}
    \captionof{figure}{Given two consecutive blurry RGB frames and synchronized CVS differential measurements from real-world captures, we reconstruct dynamic 3D Gaussians, jointly recovering camera poses, depth, 3D scene motion, and sharp renderings.}
    \label{fig:teaser}
    \vspace{2pt}
\end{center}%
}]
\begingroup
\renewcommand{\thefootnote}{\ensuremath{\ast}}
\footnotetext[0]{Equal contribution (order determined by flipping a coin).}
\renewcommand{\thefootnote}{\ensuremath{\dagger}}
\footnotetext[0]{Corresponding authors.}
\endgroup
\begin{abstract}
High-speed 4D reconstruction demands high temporal resolution, yet standard cameras suffer from exposure motion blur and large inter-frame displacements, requiring both deblurring and temporal interpolation. While high-speed cameras alleviate these issues, their bandwidth and power consumption limit practical use. The Complementary Vision Sensor (CVS) addresses this by pairing a standard RGB stream with hardware-synchronized spatial difference ($\mathcal{SD}$) and temporal difference ($\mathcal{TD}$) signals. We present a feed-forward framework that jointly reconstructs camera poses, depth, scene motion, and dynamic 3D Gaussians from consecutive blurry RGB frames and CVS differential measurements.
Our feature encoder first deblurs RGB endpoints using exposure-time \(\mathcal{TD}\) and \(\mathcal{SD}\) signals to obtain deblurred representations, and then queries them with inter-frame \(\mathcal{SD}\) streams to interpolate dense temporal tokens.
To improve generalization on real captures, beyond 3D-annotated datasets, we leverage unlabeled videos regularized by pseudo-labels from foundation models and differentiable rendering. Evaluations on synthetic benchmarks and real CVS captures achieve state-of-the-art performance, outperforming both RGB reconstruction baselines and CVS-guided multi-stage pipelines across all tasks.

\end{abstract}
\vspace{-13.65pt}

\section{Introduction}
\label{sec:intro}
\vspace{-2.68pt}
Reconstructing 4D scenes from monocular videos is a fundamental problem in computer vision and graphics, with applications in virtual reality~\cite{kim2025play4d}, cinematic production~\cite{wu2026experiments,sun2025infinite}, telepresence~\cite{Gafni_2021_CVPR}, and sports replay~\cite{jiao2026sports}. Recent methods have gradually shifted from per-scene optimization~\cite{stearns2024marbles,lei2025mosca,wang2025shapeofmotion,kim2024wild4dgs,luiten2024dynamic3dgs} to feed-forward reconstruction~\cite{ren2024l4gm,lin2026movies,hur2026ufo4d,yan2026taylorflow,xu20254dgt}, due to their fast inference, which eliminates the costly per-scene test-time optimization.
These methods, however, typically assume ideal imaging conditions, which often break down in highly dynamic scenes. Large camera or scene motions introduce severe motion blur and large inter-frame displacements: the former obscures fine spatial details, while both disrupt reliable temporal correspondences. The entanglement of camera and object motion further complicates the recovery of scene geometry and dynamics. Consequently, jointly predicting scene geometry, appearance, camera poses, and object motion remains challenging in such scenarios.

Unlike high-speed frame-based cameras, whose dense sampling incurs substantial bandwidth, power, and storage demands that limit continuous recording, the Complementary Vision Sensor (CVS)~\cite{yang2024vision} offers a novel sensing paradigm that decouples visual information into two complementary pathways. One captures a 30~FPS RGB video stream that provides dense, full-color scene appearance, while the other captures a high-speed ($\ge 757$~FPS), sparse, multi-bit spatiotemporal differential stream. In the differential pathway, spatial-difference ($\mathcal{SD}$) measurements preserve high-frequency edge and structural information, while temporal-difference ($\mathcal{TD}$) measurements capture intensity changes and motion cues. The two pathways are spatially aligned and temporally synchronized at the hardware level.
Prior studies have demonstrated that CVS provides essential appearance, structure, and motion cues for high-temporal-resolution video reconstruction~\cite{lin2026brain,meng2025diffusion}, motion deblurring~\cite{meng2026spatio}, and 3D object tracking~\cite{wang2026bcp3d}. However, exploiting these complementary signals to jointly estimate depth, camera parameters, and scene motion while enabling novel view synthesis (NVS) remains unexplored.

\begin{figure*}[t]
  \centering
  \includegraphics[width=\linewidth]{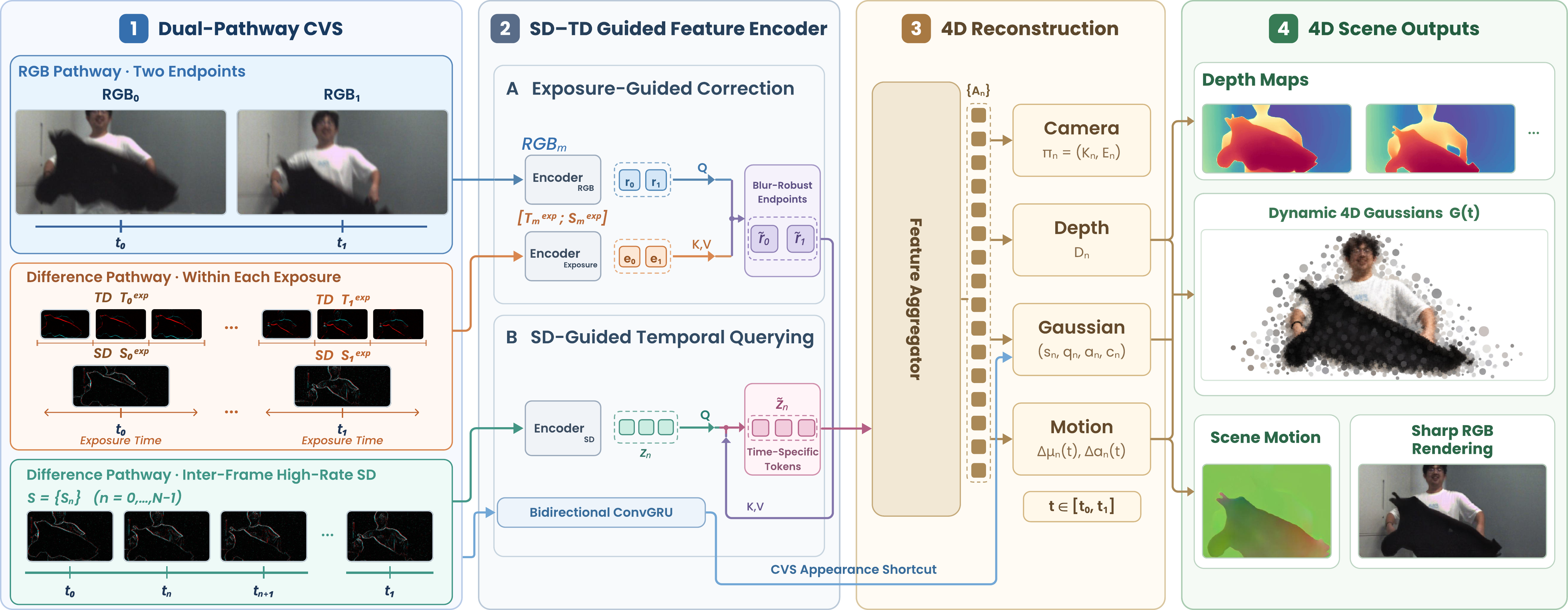}
  \vspace{-17pt}
  \caption{\textbf{Pipeline Overview.} Given consecutive blurry RGB frames and synchronized CVS differential measurements, our $\mathcal{SD}$--$\mathcal{TD}$--guided feature encoder deblurs endpoint representations and interpolates temporally dense visual tokens. A foundation aggregator then jointly decodes camera poses, depth maps, 3D Gaussian attributes, and continuous scene flow for sharp 4D novel-view synthesis.}
  \label{fig:pipeline}
  \vspace{-12pt}
\end{figure*}

To this end, we introduce a unified feed-forward framework that combines pretrained 3D priors with complementary CVS observations for temporally dense 4D reconstruction (\cref{fig:pipeline}).
Our key insight is to use high-rate differential measurements to resolve scene structure and motion between low-rate blurry RGB appearance anchors.
Specifically, our \(\mathcal{SD}\)--\(\mathcal{TD}\)--Guided Feature Encoder first corrects blur-degraded RGB features using differential measurements. Each high-rate \(\mathcal{SD}\) observation then retrieves appearance information from the corrected features, mapping complementary CVS signals into temporally dense tokens within a unified feature space.
Building on a pretrained 3D foundation model~\cite{Wang_2026_CVPR}, we introduce a Gaussian attribute head to predict visual properties and a time-conditioned motion head to estimate 3D displacements and opacity changes at queried timestamps. Gaussian 3D positions are obtained by unprojecting the predicted depth maps using the estimated camera parameters, enabling dynamic scene reconstruction and novel-view synthesis.

A remaining difficulty is generalization to real CVS captures. Existing datasets with ground-truth 3D supervision (e.g., camera parameters, depth, or tracking trajectories) cover a limited range of scene dynamics and camera trajectories, causing models trained solely on these data to degrade on in-the-wild CVS captures~\cite{yang2024vision}.
To improve generalization, we adopt a two-stage training strategy. After training on labeled 3D data, we jointly train the model with large-scale videos without 3D annotations~\cite{nan2025openvid,chen2023sportsslomo,grauman2022ego4d,wu2026seeingfastslowlearning}. Frozen camera~\cite{Wang_2026_CVPR}, depth~\cite{Chen_2025_CVPR}, and flow~\cite{zhang2025ufm} models provide pseudo-labels for these videos to anchor the model and prevent representation collapse, while differentiable rendering supervises appearance and geometry through the shared Gaussian representation.
Further training with unlabeled videos leaves novel-view synthesis on standard benchmarks nearly unchanged, while improving pose estimation and 3D tracking. Qualitatively, we also observe improved reconstruction results on real CVS captures, especially in fast-moving regions.
\vspace{0pt plus 2.5pt}

\section{Related Work}
\label{sec:related_revised}
\subsection{Video Deblurring and Interpolation}
Reconstructing sharp, high-frame-rate videos from high-speed scenes is challenging due to severe exposure blur and large inter-frame displacements. Frame-based methods have evolved from separate deblurring or interpolation to joint restoration~\cite{kye2026acevfi,rota2023videorestoration,shen2020bin,oh2022demfi,shang2023joint,yan2025dcbvfi,sim2021xvfi,pan2023dstnet,nah2019recurrent,zhu2022rnnmbp,li2023amt,danier2024ldmvfi}, but the missing intra-exposure motion remains fundamentally ambiguous. To provide denser temporal cues, event cameras asynchronously record per-pixel brightness changes~\cite{gallego2022eventsurvey}, while spike cameras continuously accumulate incoming photons to fire high-frequency binary spikes~\cite{zhao2021spk2imgnet}. Both bio-inspired sensors assist video interpolation and deblurring~\cite{tulyakov2021timelens,zhang2022evdi,sun2023refid}, yet aligning their asynchronous or spike signals with RGB frames requires spatial and temporal calibration~\cite{meng2025diffusion}. Recently, the Complementary Vision Sensor (CVS) integrates RGB frames with hardware-synchronized spatial-difference ($\mathcal{SD}$) and temporal-difference ($\mathcal{TD}$) streams~\cite{yang2024vision}, enabling extreme high-speed reconstruction and motion deblurring~\cite{meng2025diffusion,meng2026spatio}. However, existing CVS methods remain limited to 2D video restoration, whereas we reconstruct cameras, geometry, 3D motion, and a renderable 4D dynamic scene.

\subsection{4D Reconstruction and Novel View Synthesis}
Classical SfM and visual SLAM estimate camera poses and scene structure through geometric optimization on feature correspondences~\cite{schonberger2016colmap,campos2021orbslam3} across video frames. Feed-forward models instead directly predict geometry and cameras from images, scaling from pairwise matching~\cite{wang2024dust3r,leroy2024mast3r} to multi-view and large-context inference~\cite{wang2025spann3r,wang2025cut3r,yang2025fast3r,cabon2025mustr,wang2025vggt,keetha2026mapanything}. Dynamic extensions further estimate time-varying point maps and 3D tracks~\cite{zhang2025monst3r,Wang_2026_CVPR,hu2025vggt4d,zhou2026page4d,fang2026more,sucar2026vdpm,karhade2025any4d,feng2025st4rtrack,zhang2026d4rt}, but they target geometric representation rather than photorealistic novel view synthesis.

Dynamic NVS builds on NeRF and 3D Gaussian Splatting~\cite{mildenhall2020nerf,kerbl3Dgaussians}. Optimization-based methods represent scene dynamics using deformation fields~\cite{pumarola2021dnerf,park2021nerfies,park2021hypernerf,yang2024deformable3dgs,huang2024scgs}, or factorized spatio-temporal fields and time-varying Gaussians~\cite{li2021nsff,fridovich2023kplanes,cao2023hexplane,luiten2024dynamic3dgs,wu20244dgs,yang2024realtime4dgs,gao2025gaussianflow,wang2026retimegs}. For casual videos, recent works introduce tracks, motion scaffolds, or uncertainty regularization~\cite{stearns2024marbles,lei2025mosca,wang2025shapeofmotion,kim2024wild4dgs,guo2026usplat4d}, though they still require per-scene optimization. Feed-forward NVS removes test-time fitting across scenes, first for static inputs~\cite{Szymanowicz_2024_CVPR,Charatan_2024_CVPR,chen2024mvsplat,zhang2024eccv-gslrm,Xu_2025_CVPR,ye2025noposplat,jin2025lvsm} and then for dynamic Gaussians~\cite{ren2024l4gm,xu20254dgt,lin2026movies,kim2026compact4d,hur2026ufo4d,yan2026taylorflow,wu2026streamsplat,chen2026dggt,yang2026neoverse,balice2026nopo4d}. These models, however, assume sharp RGB observations with reliable spatial details and correspondences.

\noindent\textbf{High-Speed Reconstruction and NVS.}
Beyond 2D restoration, recent works study high-speed 3D and 4D scene recovery. EventVGGT~\cite{ren2026eventvggt} adapts a feed-forward model to event-based monocular depth estimation, but does not synthesize novel views. Blur-aware RGB NVS models blurry observations as the integration of sharp renderings over the exposure window in static~\cite{ma2022deblurnerf,wang2023badnerf,lee2023exblurf,chen2024deblurgs,jang2025extremeblur3d} and dynamic scenes~\cite{luthra2024deblurnsff,sun2024dyblurf,bui2025moblurf,kumar2025dynamodenerf,lu2025bardgs,wu2026deblur4dgs,bui2026mobgs,liao2026mscdgs,niu2026madavatar}. Without auxiliary sensors, however, recovering missing intra-exposure motion from blurred RGB alone is severely ill-posed, and these methods still optimize each scene individually.

Event and spike cameras provide much denser temporal measurements~\cite{gallego2022eventsurvey,zhao2021spk2imgnet}, and have been applied to static 3D reconstruction~\cite{rudnev2023eventnerf,qi2023e2nerf,xiong2025event3dgs,zou2026eventsharpnerf,dai2026asyncevgs,li2025deblursplat,zhang2024spikegs,yu2024spikegs,guo2026nopesgs}, dynamic NVS~\cite{liu2025enemf,rudnev2025dynamiceventnerf,feng2025e4dgs,dai2026fasteventdgs,zhu2026dsnerf}, and multi-camera capture arrays~\cite{chen20254dslomo,Xu_2026_CVPR,ye2025spike4dgs,chang2026bullettime4d}. Still, these systems rely on per-scene optimization, require multi-camera calibration, or lack full-color appearance. To our knowledge, ours is the first feed-forward approach to use a single hardware-synchronized CVS to jointly recover cameras, depth, and 3D motion and construct a renderable 4D Gaussian scene.

\subsection{Learning 3D/4D from Unlabeled Videos}
Learning from videos without 3D annotations expands data diversity for reconstruction models. For static scenes, SelfSplat~\cite{kang2025selfsplat} and SPFSplat~\cite{huang2025spfsplat} learn geometry via rendering and reprojection losses under known intrinsics, while AnySplat~\cite{jiang2025anysplat}, RayZer~\cite{jiang2025rayzer}, and E-RayZer~\cite{zhao2026erayzer} estimate cameras and renderable representations from sharp images. For dynamic videos, self-supervised methods~\cite{wimbauer2025anycam,Wang_2026_CVPR,yuan2025egomono4d,cong2026flow3r} recover cameras and 4D point geometry but not renderable appearance, whereas dynamic Gaussian approaches like NoPo4D~\cite{balice2026nopo4d} assume known intrinsics. Our framework combines teacher pseudo-labels with rendering supervision on in-the-wild videos to improve generalization to real CVS captures, jointly predicting cameras (including intrinsics) and a renderable dynamic scene from blurry inputs.

\section{Method}
\label{sec:method}

\subsection{Preliminaries}
\textbf{Complementary Vision Sensor (CVS).}
The Complementary Vision Sensor~\cite{yang2024vision} integrates two synergistic visual pathways. The first is the RGB pathway that captures full-color frames at 30~FPS with 10-bit resolution, yielding \(\mathbf{RGB} \in \mathbb{R}^{H \times W \times 3}\). The second is a high-speed spatio-temporal difference pathway that supports an adaptive frame rate from 757 to 10,000~FPS, with pixel precision flexibly traded off from \(\pm7\)-bit to \(\pm1\)-bits. This pathway produces a spatial difference map \(\mathcal{SD} \in \mathbb{R}^{H \times W \times 2}\) and a temporal difference map \(\mathcal{TD} \in \mathbb{R}^{H \times W \times 1}\), defined as:

\begin{align}
\mathcal{SD} &= \operatorname{Concat}\left(\nabla_{+45^\circ} I;\, \nabla_{-45^\circ} I\right), \\
\mathcal{TD} &= \nabla_t I,
\end{align}
where \(I \in \mathbb{R}^{H \times W}\) denotes the incident light intensity, \(\nabla_{\pm45^\circ}\) represent the spatial gradient operators computed along the \(+45^\circ\) and \(-45^\circ\) directions (realized by the cross-pixel circuit architecture of the sensor), \(\operatorname{Concat}(\cdot)\) denotes concatenation along the channel dimension, and \(\nabla_t\) is the temporal gradient operator. For our task, we use \(\mathcal{TD}\) measurements captured during each RGB exposure and the \(\mathcal{SD}\) measurement at its midpoint to resolve intra-exposure motion blur, while the high-rate \(\mathcal{SD}\) sequence between consecutive RGB frames captures the intervening scene evolution.

\noindent\textbf{Problem formulation.}
Let \(\mathbf{RGB}_0\) and \(\mathbf{RGB}_1\) denote two consecutive, potentially blurry RGB frames with exposure-center timestamps \(t_0\) and \(t_1\). During the exposure of each RGB frame \(\mathbf{RGB}_m\), where \(m\in\{0,1\}\), CVS records \(K\) temporal-difference measurements \(\mathcal{T}_m^{\mathrm{exp}}=\{\mathbf{T}_{m,k}^{\mathrm{exp}}\}_{k=1}^{K}\). It also records a high-rate spatial-difference sequence \(\mathcal{S}=\{\mathbf{S}_n\}_{n=0}^{N-1}\) at timestamps \(\tau_n\) spanning \([t_0,t_1]\), with \(\tau_0=t_0\) and \(\tau_{N-1}=t_1\). Thus, \(\mathbf{S}_0\) and \(\mathbf{S}_{N-1}\) coincide with the exposure centers of \(\mathbf{RGB}_0\) and \(\mathbf{RGB}_1\), respectively. The complete input is
\begin{equation}
    \mathcal{X}
    = \bigl(
      \mathbf{RGB}_0,\mathbf{RGB}_1,
      \mathcal{T}_0^{\mathrm{exp}},
      \mathcal{T}_1^{\mathrm{exp}},
      \mathcal{S}
      \bigr).
    \label{eq:cvs_input}
\end{equation}

Given \(\mathcal{X}\), our model predicts a depth map \(\mathbf{D}_n\) and camera \(\boldsymbol{\pi}_n=(\mathbf{K}_n,\mathbf{E}_n)\) for each CVS timestamp \(\tau_n\), where \(\mathbf{K}_n\) and \(\mathbf{E}_n\) are the intrinsics and camera-to-world transformation. Each source frame yields pixel-aligned Gaussian parameter maps \(\mathbf{g}_n=(\boldsymbol{\mu}_n,\mathbf{s}_n,\mathbf{q}_n,\alpha_n,\mathbf{c}_n)\), denoting position, scale, rotation, opacity, and appearance, respectively. In particular, \(\boldsymbol{\mu}_n\) is obtained by unprojecting \(\mathbf{D}_n\) through \(\boldsymbol{\pi}_n\).
  To reconstruct the scene at an arbitrary query time \(\tau\in[t_0,t_1]\), the model further predicts 3D displacements and opacity residuals that transform the source Gaussians \(\{\mathbf{g}_n\}_{n=0}^{N-1}\) into a dynamic scene representation \(\mathcal{G}(\tau)\). The model output is

\begin{equation}
    f_\theta(\mathcal{X},\tau)
      = \bigl(\mathcal{G}(\tau),\boldsymbol{\Pi}\bigr),
    \qquad
    \boldsymbol{\Pi}=\{\boldsymbol{\pi}_n\}_{n=0}^{N-1},
    \label{eq:problem_formulation}
\end{equation}
where \(\boldsymbol{\Pi}\) denotes the set of predicted source cameras. The reconstructed Gaussians can then be differentiably rendered into sharp images from arbitrary times and viewpoints~\cite{kerbl3Dgaussians}.

\subsection{\texorpdfstring{$\boldsymbol{\mathcal{SD}}$--$\boldsymbol{\mathcal{TD}}$}{SD--TD}--Guided Feature Encoder}
\label{sec:feature_encoding}
The goal of our encoder is to fuse three sensing modalities. RGB provides color and semantics but is temporally sparse and blurry. In contrast, exposure-time \(\mathcal{TD}\) captures motion cues during each RGB exposure, while high-rate \(\mathcal{SD}\) captures scene structure at intermediate timestamps; both are spatially sparse and lack color information. Accordingly, we first refine the features of the two input RGB frames using differential measurements, then construct a temporally dense token sequence. This ordering mitigates the propagation of blur-degraded features to intermediate timestamps.

\noindent\textbf{{How to obtain blur-free RGB endpoints?}}
For endpoint \(m\in\{0,1\}\), we concatenate the \(K\) exposure-time \(\mathcal{TD}\) measurements \(\mathcal{T}^{\mathrm{exp}}_m\) with the exposure-center \(\mathcal{SD}\) measurement \(\mathbf{S}^{\mathrm{exp}}_m\) along the input-channel dimension and process them using a ViT-Style~\cite{dosovitskiy2020vit} encoder \(\operatorname{Enc}_{\mathrm{exp}}\). In parallel, an RGB encoder \(\operatorname{Enc}_{\mathrm{rgb}}\) extracts appearance features from \(\mathbf{RGB}_m\). At selected encoder layers \(\ell\), the RGB tokens query their synchronized exposure tokens:
\begin{equation}
\begin{aligned}
    \mathbf{r}_m^\ell
    &= \operatorname{Enc}_{\mathrm{rgb}}^\ell(\mathbf{RGB}_m), \\
    \mathbf{e}_m^\ell
    &= \operatorname{Enc}_{\mathrm{exp}}^\ell\!\left(
        [\mathcal{T}^{\mathrm{exp}}_m;
         \mathbf{S}^{\mathrm{exp}}_m]\right), \\
    \widetilde{\mathbf{r}}_m^\ell
    &= \mathbf{r}_m^\ell
      + \operatorname{CA}_{\mathrm{exp}}^\ell\!\left(
          \mathbf{r}_m^\ell,\mathbf{e}_m^\ell\right).
\end{aligned}
    \label{eq:feature_deblur}
\end{equation}
Here, \(\operatorname{CA}(\mathbf q,\mathbf x)\) denotes cross-attention with \(\mathbf q\) as queries and \(\mathbf x\) as keys and values. Intuitively, the residual form preserves the RGB encoder's appearance prior while injecting synchronized edge and temporal-change cues from CVS. We refer to \(\widetilde{\mathbf r}_0\) and \(\widetilde{\mathbf r}_1\) as blur-free endpoint features as they are latent representations rather than deblurred images.

\noindent\textbf{{How to interpolate temporally dense visual tokens?}}
After refining the blurry RGB feature, a ViT-Style structural encoder \(\operatorname{Enc}_{\mathrm{sd}}\)~\cite{dosovitskiy2020vit} processes each middle timestep high-rate \(\mathcal{SD}\) measurement. The resulting token \(\mathbf z_n^\ell\) identifies structures at \(t_n\) but lacks complete appearance. We therefore use it to query a shared appearance memory \(\mathbf{H}^\ell\) formed by the two blur-free endpoints:
\begin{equation}
\begin{aligned}
    \mathbf{z}_n^\ell
    &= \operatorname{Enc}_{\mathrm{sd}}^\ell(\mathbf{S}_n), \\
    \mathbf{H}^\ell
    &= [\widetilde{\mathbf{r}}_0^\ell+\boldsymbol{\tau}_0;
        \widetilde{\mathbf{r}}_1^\ell+\boldsymbol{\tau}_1], \\
    \widetilde{\mathbf{z}}_n^\ell
    &= \mathbf{z}_n^\ell
      + \operatorname{CA}_{\mathrm{int}}^\ell\!\left(
          \mathbf{z}_n^\ell,\mathbf{H}^\ell\right).
\end{aligned}
    \label{eq:feature_interpolation}
\end{equation}
The learned role embeddings \(\boldsymbol\tau_0\) and \(\boldsymbol\tau_1\) are broadcast over the spatial tokens and identify the past and future endpoints. The \(\mathcal{SD}\) query preserves the structure at specific timestamps, whereas attending to a shared appearance memory allows the network to retrieve appearance from both endpoints. The same \(\mathcal{SD}\) query mechanism is used for both endpoint and intermediate timestamps, which leads to a symmetric sequence of feature representations.

Together, \(\operatorname{Enc}_{\mathrm{exp}}\), \(\operatorname{Enc}_{\mathrm{rgb}}\), and \(\operatorname{Enc}_{\mathrm{sd}}\) repurpose the visual encoding stage of VGGT-$\Omega$~\cite{Wang_2026_CVPR} for CVS measurements so that at the final layer \(L\), the tokens \(\widetilde{\mathbf{z}}_n^L\) follow the same interface as those of the original image encoder.

\subsection{4D Gaussian Reconstruction}
\label{sec:gaussian_reconstruction}

Given temporally dense tokens $\{\widetilde{\mathbf{z}}_n^L\}_{n=0}^{N-1}$ from the $\mathcal{SD}$--$\mathcal{TD}$--guided feature encoder, we append a sinusoidal encoding of each source timestamp and feed them into the backbone aggregator of VGGT-$\Omega$~\cite{Wang_2026_CVPR}. Its camera and depth heads decode the aggregated features \(\{\mathbf A_n\}\), while a DPT-style~\cite{ranftl2021vision} Gaussian head predicts the remaining pixel-aligned attributes
:
\begin{equation}
\begin{aligned}
    \boldsymbol{\pi}_n
        &= \mathcal{H}_{\mathrm{cam}}^{\Omega}(\mathbf{A}_n), \\
    \mathbf{D}_n
        &= \mathcal{H}_{\mathrm{depth}}^{\Omega}(\mathbf{A}_n), \\
    (\mathbf{s}_n,\mathbf{q}_n,a_n,\mathbf{c}_n)
        &= \mathcal{H}_{\mathrm{gs}}(\mathbf{A}_n), \\
    \boldsymbol{\mu}_n
        &= \operatorname{Unproj}(\mathbf{D}_n,\boldsymbol{\pi}_n).
\end{aligned}
\label{eq:gaussian_decoding}
\end{equation}
Additionally, a time-conditioned motion head~\cite{lin2026movies} is adopted to predict the world-space displacement $\Delta\boldsymbol{\mu}_n(t)$ and opacity residual $\Delta a_n(t)$ at a query \(t\in[t_0,t_1]\). The resulting dynamic Gaussian set is
\begin{equation}
\mathcal{G}(t)=
\bigcup_{n=0}^{N-1}
\left\{
\boldsymbol{\mu}_n+\Delta\boldsymbol{\mu}_n(t),
\mathbf{s}_n,\mathbf{q}_n,
\phi_\alpha\!\left(a_n+\Delta a_n(t)\right),
\mathbf{c}_n
\right\},
\label{eq:dynamic_gaussians}
\end{equation}
which instantiates \cref{eq:problem_formulation}. Similar to previous methods~\cite{lin2026movies,hur2026ufo4d,yang2026neoverse,balice2026nopo4d}, we complement the patch-based Gaussian head with a lightweight shortcut for rich local appearance details from input signals. Specifically, to accommodate multiple input modalities, we bidirectionally propagate multi-scale features from the high-rate $\mathcal{SD}$ sequence with ConvGRUs~\cite{meng2026cogenrecunifiedgenerativeframework, ballas2016delving} and decode them into a residual added to the output of $\mathcal{H}_{\mathrm{gs}}$.

\subsection{Training}
\label{sec:semi_self_supervised}

\subsubsection{Dataset Curation}
\label{sec:dataset_curation}

We combine static and dynamic 3D datasets annotated with subsets of camera parameters, depth, and 3D point tracks~\cite{wang2020tartanair,karaev2023dynamicstereo,zheng2023pointodyssey,mehl2023spring,cabon2020vkitti2,jin2025stereo4d,zheng2025realcam,greff2022kubric}. In the second training stage, we use diverse videos without 3D annotations~\cite{nan2025openvid,chen2023sportsslomo,grauman2022ego4d,wu2026seeingfastslowlearning} to broaden the distributions of appearance, scene motion, viewpoints.
We synthesize CVS measurements from RGB sequences using the official open-source CVS simulator, which models the sensor's pixel architecture, spatiotemporal sampling scheme, and noise characteristics. This simulator has been validated in prior studies~\cite{lin2026brain,lin2025csvo,yang2024vision}. Each blurry RGB endpoint is generated by averaging sharp frames within a symmetric temporal window centered at the endpoint timestamp, with the window length randomly sampled from $\{1,3,5,7,9,11\}$ frames during training.
To construct $\mathcal{T}^{\mathrm{exp}}_0$ and $\mathcal{T}^{\mathrm{exp}}_1$, we compute and quantize temporal differences from the GT sharp frames within the two exposure windows. Similarly, diagonal spatial differences are computed across frames spanning $[t_0, t_1]$ to yield $\mathcal{S}$. This exposes the model to nearly sharp to strongly blurred RGB inputs.

\subsubsection{Supervision on Labeled 3D Data}
\label{sec:labeled_supervision}
For a labeled sample, we activate the losses supported by its available annotations and optimize
\begin{equation}
\begin{aligned}
    \mathcal{L}_{\mathrm{label}}
    ={}& \lambda_{\mathrm{r}}\mathcal{L}_{\mathrm{render}}
    + \lambda_{\mathrm{d}}\mathcal{L}_{\mathrm{depth}}
    + \lambda_{\mathrm{p}}\mathcal{L}_{\mathrm{point}} \\
    &+ \lambda_{\mathrm{c}}\mathcal{L}_{\mathrm{camera}}
    + \lambda_{\mathrm{m}}\mathcal{L}_{\mathrm{motion}}.
\end{aligned}
    \label{eq:labeled_objective}
\end{equation}
The rendering loss $\mathcal{L}_{\mathrm{render}}$ compares images rasterized from \(\mathcal G(t)\) against ground-truth target views using pixel-wise MSE and LPIPS~\cite{zhang2018unreasonable}. Following feed-forward 3D reconstruction objectives~\cite{Wang_2026_CVPR}, \(\mathcal L_{\mathrm{depth}}\) supervises both decoded and rendered depth~\cite{ye2025gsplat} with valid-pixel value and spatial-gradient terms. The point maps obtained by unprojecting the decoded depth are additionally supervised in the canonical camera space by \(\mathcal L_{\mathrm{point}}\)~\cite{wang2024dust3r}.

For camera prediction, we follow VGGT-$\Omega$~\cite{Wang_2026_CVPR} and supervise translation, rotation, and field of view. In addition to the per-frame terms, we match focal-length changes over multiple temporal strides:
\begin{equation}
    \mathcal{L}_{\mathrm{TGM}}
    = \sum_{s\in\mathcal{R}} w_s
      \left\|
      \Delta_s\log\widehat{\mathbf f}
      -\Delta_s\log\mathbf f^\star
      \right\|_1,
    \label{eq:focal_tgm}
\end{equation}
where \(\mathbf f=(f_x,f_y)\), \(\Delta_s\mathbf y_n=\mathbf y_{n+s}-\mathbf y_n\), and \(\mathcal R\) is the set of temporal strides. The logarithm penalizes relative rather than absolute focal changes. We include \(\mathcal L_{\mathrm{TGM}}\) in \(\mathcal L_{\mathrm{camera}}\) to encourage temporally consistent focal variation.

We supervise world-space motion wherever 3D tracks are available. For a track \(p\) observed at source timestamp \(t_n\) and query timestamp \(t\), the target displacement is \(\Delta\mathbf x_{n,p}^{\star}(t)=\mathbf x_p^{\star}(t)-\mathbf x_p^{\star}(t_n)\). We sample the predicted Gaussian displacement at the corresponding source pixel and average an \(\ell_1\) error over valid track observations:
\begin{equation}
    \mathcal{L}_{\mathrm{motion}}
    = \frac{1}{N_{\mathrm{pts}}}
      \sum_{n,p,t}
      \left\|
      \Delta\widehat{\boldsymbol{\mu}}_{n,p}(t)
      -\Delta\mathbf{x}^{\star}_{n,p}(t)
      \right\|_1.
    \label{eq:world_motion_loss}
\end{equation}

\subsubsection{Supervision on Unlabeled Videos}
\label{sec:unlabeled_supervision}
Labeled 3D datasets cover only a limited distribution of cameras, scenes, and motions. To improve generalization to real CVS captures, we jointly train on labeled data \(\mathcal D_l\) and diverse videos \(\mathcal D_u\) without 3D annotations. Frozen camera, depth, and flow teachers provide pseudo-labels for these videos, which we combine with rendering supervision. For samples from \(\mathcal D_u\), the objective is
\begin{equation}
\begin{aligned}
&\mathcal{L}_{u} =
\lambda_{\mathrm r}\mathcal{L}_{\mathrm{render}}
+\lambda_{\mathrm c}^{u}\mathcal{L}_{\mathrm{camera}}^{\Omega}
+\lambda_{\mathrm d}^{u}\mathcal{L}_{\mathrm{depth}}^{\mathrm{VDA}}
+\lambda_{\mathrm f}^{u}\mathcal{L}_{\mathrm{flow}}^{\mathrm{UFM}}, \\
&\mathcal{L}_{\mathrm{joint}} =
\mathbb{E}_{x\sim\mathcal{D}_{l}}[\mathcal{L}_{\mathrm{label}}(x)]
+\mathbb{E}_{x\sim\mathcal{D}_{u}}[\mathcal{L}_{u}(x)].
\end{aligned}
\label{eq:joint_training_objective}
\end{equation}

We use a frozen VGGT-$\Omega$ teacher~\cite{Wang_2026_CVPR} to predict pseudo intrinsics and extrinsics from the original sharp RGB sequence. The camera loss reuses the supervised translation, rotation, FoV, and focal-change terms. These pseudo-labels supervise camera prediction on videos without ground-truth camera annotations. For geometry, VDA~\cite{Chen_2025_CVPR} provides pseudo-depth labels, and we directly adopt its loss to supervise both decoded and rendered depth. A frozen UFM teacher~\cite{zhang2025ufm} predicts dense 2D flow, confidence, and covisibility for sampled temporal pairs. To obtain student flow, we transport each Gaussian to both query times, project the two positions using their predicted cameras, and alpha-composite the induced 2D displacement in the source view~\cite{gao2025gaussianflow,wang2026retimegs}. We then apply a robust \(\ell_1\) loss over pixels that are covisible and sufficiently confident according to the teacher. This loss constrains projected motion while remaining differentiable with respect to both camera and 3D motion. Additionally, $\mathcal{L}_{\mathrm{render}}$ compares the rendered and original sharp frames using MSE and LPIPS.

The model is trained in two stages: we first optimize $\mathcal{L}_{\mathrm{label}}$ on $\mathcal{D}_l$ until convergence, and then jointly optimize $\mathcal{L}_{\mathrm{joint}}$ using the combined dataset $\mathcal{D}_l \cup \mathcal{D}_u$.

\section{Experiments}
\label{sec:experiments}
\begin{figure*}[htbp]
    \centering
    \includegraphics[width=\linewidth]{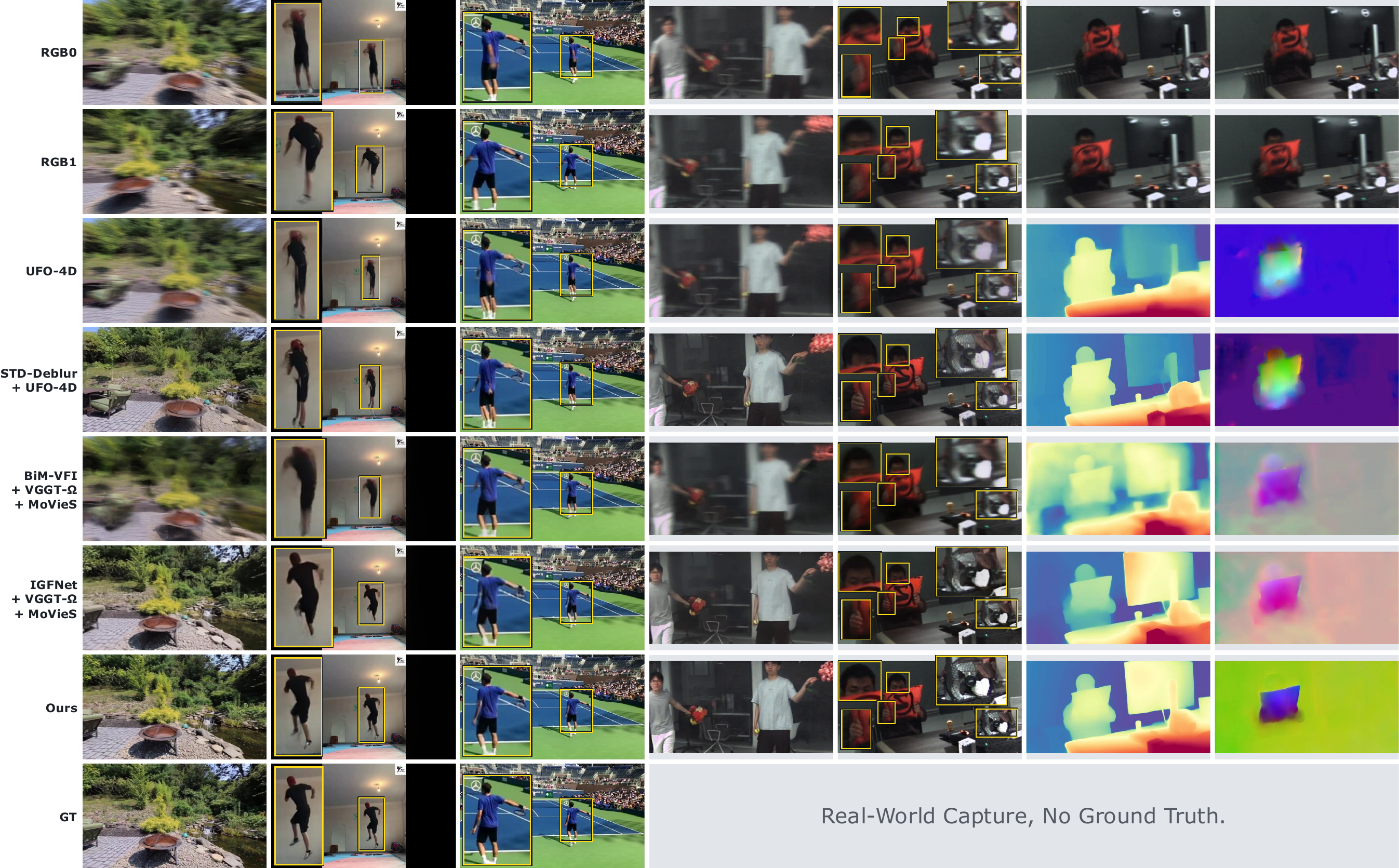}
    \vspace{-16pt}
    \caption{\textbf{Qualitative comparison.} Results on real CVS capture as well as test split from RealEstate10K~\cite{zhou2018stereo}, SportsSloMo~\cite{chen2023sportsslomo}, and SloMo-44K~\cite{wu2026seeingfastslowlearning}, showing interpolated view synthesis, depth estimation, and 3D scene motion.}
    \label{fig:comparison_main}
    \vspace{-13pt}
\end{figure*}

\subsection{Experimental Setup}
\label{sec:general_experimental_setup}

\noindent\textbf{Evaluation.}
We evaluate NVS on Stereo4D~\cite{jin2025stereo4d} and
RealEstate10K~\cite{zhou2018stereo}; depth on Bonn~\cite{palazzolo2019refusion},
Stereo4D, and Sintel~\cite{butler2012sintel}; camera pose on Stereo4D,
RealEstate10K, and Sintel; and 3D tracks on
Panoptic Studio~\cite{joo2019panoptic}, Aria Digital
Twin~\cite{pan2023aria}, and Stereo4D~\cite{jin2025stereo4d}.
We synthesize CVS measurements using the official open-source CVS simulator~\cite{lin2026brain},
and using exposure windows of $\{1,3,5,7,9,11\}$ frames to synthesize blurry RGB frames. For two-frame-input comparison methods (denoted by \(\mathrm{2F}\)), depth and camera pose are evaluated only at the
decoded endpoints. Dense methods evaluate depth and camera pose at all 13 timestamps. For 3D tracking, we initialize queries only in the first frame and evaluate across all 13 timestamps. For NVS, we use
all timestamps and the same targets for every method.  On Stereo4D, we
reconstruct from the left-view sequence and
evaluate the synchronized right-view sequence within its valid stereo mask,
measuring dynamic scenes.
On RealEstate10K, frames skipped and not used as reconstruction inputs serve as novel-view targets.
The main comparison uses a pixel budget of 204,800 ($320\times640$). The quantitative ablation in~\Cref{tab:ablation_modalities}
uses a pixel budget of 50,176 ($224\times224$).
All evaluations preserve aspect ratio.  We report PSNR,
SSIM~\cite{wang2004ssim}, and LPIPS~\cite{zhang2018unreasonable} for NVS, and
AbsRel, $\delta_1$, and $\delta_2$~\cite{eigen2014depth} for scale-aligned depth.
Camera trajectories and target rendering poses are aligned by a source-camera
Sim(3); trajectories are evaluated with
ATE and RPE~\cite{sturm2012benchmark}.  We scale each 3D-track clip by a single
global median~\cite{koppula2024tapvid3d} and report normalized EPE3D and
$\delta^{3\mathrm D}_{.05/.10}$~\cite{lin2026movies}.

\noindent\textbf{Implementation details.}
For faster convergence, we pretrain the $\mathcal{SD}$--$\mathcal{TD}$--guided feature encoder by aligning its features at each layer with the corresponding features of the original VGGT-$\Omega$ RGB encoder~\cite{Wang_2026_CVPR}, whose architecture follows DINOv3~\cite{simeoni2025dinov3}, using cosine similarity. The teacher encoder takes sharp frames as input, whereas our encoder takes the two blurry endpoints and the intermediate $\mathcal{TD}$/$\mathcal{SD}$ measurements.  The aggregator, camera, and depth heads are initialized from the released VGGT-$\Omega$ weights, while the Gaussian and motion heads are initialized randomly. We first train on labeled datasets for 40k iterations at a $224\times224$ pixel budget with an effective batch size of 72. Next, we train jointly on labeled and unlabeled datasets for 25k iterations at $224\times224$ with an effective batch size of 112, followed by a final 20k iterations at an increased resolution of $320\times640$ with an effective batch size of 32. Throughout all stages, we process clips of 13 timestamps augmented by random resized crops with an aspect ratio in $[0.5, 2.0]$.
We optimize with AdamW~\cite{loshchilov2019decoupled} using $(\beta_1,\beta_2)=(0.9,0.95)$ and weight decay $0.05$. Effective learning rates are $10^{-4}$ for prediction heads and $10^{-5}$ for the encoder and backbone, both reduced tenfold in the joint labeled--unlabeled stage. Each stage applies a 1,000-step warm-up~\cite{goyal2017accurate} and cosine decay~\cite{loshchilov2017sgdr} to $10^{-7}$, with gradient clipping at $1.0$~\cite{pascanu2013difficulty}. We adopt bfloat16 mixed precision~\cite{kalamkar2019bfloat16}, activation checkpointing~\cite{chen2016sublinear}, and gsplat~\cite{ye2025gsplat}. Training all stages requires approximately five days on eight NVIDIA H200 GPUs.

\subsection{Comparison}
\label{sec:comparison}
To our knowledge, no existing method or benchmark directly addresses feed-forward high-speed 4D reconstruction from blurry RGB frames. We therefore construct comparison pipelines by cascading existing methods to evaluate three aspects: 1) the necessity of CVS-guided deblurring, 2) the necessity of temporally dense CVS observations, and 3) the benefit of our unified feed-forward model compared with a multi-stage reconstruction pipeline using the same inputs.
As a naive baseline, we apply UFO-4D~\cite{hur2026ufo4d} to the two blurry RGB frames without CVS measurements, representing a conventional RGB camera paired with feed-forward 4D reconstruction in high-speed scenes. We further construct three multi-stage baselines: (i) STD-Deblur~\cite{meng2026spatio} uses synchronized $\mathcal{TD}$/$\mathcal{SD}$ signals to restore the sharp endpoints before UFO-4D; (ii) BiM-VFI~\cite{seo2024bimvfidirectionalmotionfieldguided} interpolates 13 RGB frames, followed by VGGT-$\Omega$~\cite{Wang_2026_CVPR} for cameras and MoVieS~\cite{lin2026movies} for 4D reconstruction; and (iii) IGFNet~\cite{lin2026brain} replaces BiM-VFI with $\mathcal{TD}$/$\mathcal{SD}$-guided joint deblurring and interpolation, using the same reconstruction backend. The first two methods decode only 2 RGB frames, whereas the latter two produce temporally dense predictions at all timestamps. All baselines use the protocol in~\Cref{sec:general_experimental_setup}.

\begin{table*}[t]
    \centering
    \caption{
    \textbf{Quantitative comparison.}
    Backgrounds denote the
    \ranklabel{color1}{1st}, \ranklabel{color2}{2nd}, and
    \ranklabel{color3}{3rd} result for each dataset and metric.
    Superscript \(\mathrm{2F}\) denotes two-frame-input methods. For these methods, parentheses indicate depth and camera evaluation only at the RGB endpoints.
    }
    \label{tab:comparison_all}
    \vspace{-2pt}
    \scriptsize
    \setlength{\tabcolsep}{0.80pt}
    \renewcommand{\arraystretch}{1.10}
    \setlength{\extrarowheight}{0.35pt}
    \renewcommand{\tabularxcolumn}[1]{m{#1}}
    \setlength{\aboverulesep}{0pt}
    \setlength{\belowrulesep}{0pt}
    \newcommand{\cmptaskrulegap}{1pt}
    \newcommand{\cmptaskdivider}{%
        \specialrule{\lightrulewidth}{\cmptaskrulegap}{\cmptaskrulegap}}
    \newsavebox{\cmpgraypanelreference}
    \sbox{\cmpgraypanelreference}{%
        \makecell[c]{IGFNet\\+ VGGT-$\Omega$\\+ MoVieS}}
    \newcommand{\cmpgraypanel}[2]{%
        \begingroup
        \setlength{\fboxsep}{0pt}%
        \rule[\dimexpr-\dp\cmpgraypanelreference-\resultcellinset\relax]
            {0pt}{\dimexpr\ht\cmpgraypanelreference+\dp\cmpgraypanelreference
                +2\resultcellinset\relax}%
        \colorbox{black!6}{%
            \makebox[#1][c]{%
                \vphantom{\usebox{\cmpgraypanelreference}}#2}}%
        \endgroup}
    \newcommand{\cmpgrayfixed}[1]{%
        \makebox[0pt][c]{%
            \cmpgraypanel{\dimexpr\linewidth+2\tabcolsep
                -2\resultcellinset\relax}{#1}}}
    \newcommand{\cmpgraygroupend}[1]{%
        \makebox[0pt][c]{%
            \hbox{%
                \kern-\dimexpr\linewidth+2\tabcolsep\relax
                \cmpgraypanel{\dimexpr3\linewidth+6\tabcolsep
                    -2\resultcellinset\relax}{#1}%
                \kern\dimexpr\linewidth+2\tabcolsep\relax}}}
    \newcommand{\cmpmetricslash}{%
        \nobreak\hspace{0.22em}/\nobreak\hspace{0.22em}}
    \newcommand{\twopf}[1]{(#1)}
    \begin{tabularx}{\linewidth}{@{}
        >{\centering\arraybackslash}m{0.165\linewidth}
        >{\centering\arraybackslash}m{0.128\linewidth}
        *{15}{Y}@{}}
        \specialrule{\heavyrulewidth}{0pt}{\cmptaskrulegap}
        \cmpgrayfixed{\textbf{Task / metrics}}
        & \cmpgrayfixed{\textbf{Dataset}}
        & {}
        & {}
        & \cmpgraygroupend{\makecell[c]{UFO-4D~\cite{hur2026ufo4d}\\(blurry RGB)\(^{\mathrm{2F}}\)}}
        & {}
        & {}
        & \cmpgraygroupend{\makecell[c]{STD-Deblur~\cite{meng2026spatio}\\+ UFO-4D~\cite{hur2026ufo4d}\(^{\mathrm{2F}}\)}}
        & {}
        & {}
        & \cmpgraygroupend{\makecell[c]{BiM-VFI~\cite{seo2024bimvfidirectionalmotionfieldguided}\\+ VGGT-$\Omega$~\cite{Wang_2026_CVPR}\\+ MoVieS~\cite{lin2026movies}}}
        & {}
        & {}
        & \cmpgraygroupend{\makecell[c]{IGFNet~\cite{lin2026brain}\\+ VGGT-$\Omega$~\cite{Wang_2026_CVPR}\\+ MoVieS~\cite{lin2026movies}}}
        & {}
        & {}
        & \cmpgraygroupend{\makecell[c]{\textbf{Ours}}} \\
        \addlinespace[\cmptaskrulegap]
        \cmidrule(r){1-2}\cmidrule(lr){3-5}\cmidrule(lr){6-8}
        \cmidrule(lr){9-11}\cmidrule(lr){12-14}\cmidrule(l){15-17}
        \addlinespace[\cmptaskrulegap]

        \multirow[c]{2}{=}[0.20ex]{\centering\makecell[c]{\textbf{NVS}\\[1.2pt]
            PSNR\(\mathord{\uparrow}\)\cmpmetricslash
            SSIM\(\mathord{\uparrow}\)\cmpmetricslash
            LPIPS\(\mathord{\downarrow}\)}}
        & Stereo4D~\cite{jin2025stereo4d}
        & \tbest{23.96} & \tbest{0.76} & 0.18
        & \sbest{24.30} & \sbest{0.78} & \sbest{0.12}
        & 23.30 & 0.73 & 0.22
        & 23.85 & \tbest{0.76} & \tbest{0.17}
        & \best{\textbf{24.74}} & \best{\textbf{0.80}} & \best{\textbf{0.11}} \\
        & \makecell[c]{Re10K~\cite{zhou2018stereo}}
        & 20.19 & 0.65 & 0.28
        & 19.99 & 0.64 & \tbest{0.21}
        & \tbest{21.00} & \tbest{0.70} & 0.30
        & \sbest{25.32} & \sbest{0.83} & \sbest{0.18}
        & \best{\textbf{25.77}} & \best{\textbf{0.84}} & \best{\textbf{0.10}} \\
        \cmptaskdivider

        \multirow[c]{3}{=}[-0.20ex]{\centering\makecell[c]{\textbf{Depth}\\[1.2pt]
            AbsRel\(\mathord{\downarrow}\)\cmpmetricslash
            \(\delta_1\mathord{\uparrow}\)\cmpmetricslash
            \(\delta_2\mathord{\uparrow}\)}}
        & Bonn~\cite{palazzolo2019refusion}
        & \twopf{0.071} & \twopf{0.938} & \twopf{0.976}
        & \sbest{\twopf{0.045}} & \sbest{\twopf{0.975}} & \sbest{\twopf{0.991}}
        & 0.110 & 0.893 & 0.966
        & \tbest{0.053} & \tbest{0.973} & \tbest{0.990}
        & \best{\textbf{0.039}} & \best{\textbf{0.987}} & \best{\textbf{0.996}} \\
        & Stereo4D~\cite{jin2025stereo4d}
        & \tbest{\twopf{0.117}} & \tbest{\twopf{0.869}} & \tbest{\twopf{0.958}}
        & \best{\textbf{\twopf{0.097}}} & \best{\textbf{\twopf{0.896}}} & \best{\textbf{\twopf{0.973}}}
        & 0.133 & 0.844 & 0.945
        & 0.119 & 0.865 & 0.953
        & \sbest{0.098} & \sbest{0.892} & \sbest{0.966} \\
        & Sintel~\cite{butler2012sintel}
        & \twopf{4.559} & \twopf{0.573} & \twopf{0.726}
        & \twopf{4.277} & \tbest{\twopf{0.590}} & \tbest{\twopf{0.757}}
        & \sbest{1.262} & 0.584 & 0.723
        & \tbest{1.302} & \sbest{0.633} & \sbest{0.771}
        & \best{\textbf{0.389}} & \best{\textbf{0.774}} & \best{\textbf{0.885}} \\
        \cmptaskdivider

        \multirow[c]{3}{=}[-0.20ex]{\centering\makecell[c]{\textbf{Camera}\\[1.2pt]
            ATE\(\mathord{\downarrow}\)\cmpmetricslash
            RPE\(_{t}\mathord{\downarrow}\)\cmpmetricslash
            RPE\(_{r}\mathord{\downarrow}\)}}
        & Stereo4D~\cite{jin2025stereo4d}
        & \tbest{\twopf{0.013}} & \twopf{0.026} & \twopf{0.159}
        & \best{\textbf{\twopf{0.009}}} & \tbest{\twopf{0.018}} & \twopf{0.120}
        & 0.024 & \sbest{0.016} & \tbest{0.086}
        & 0.062 & 0.063 & \sbest{0.045}
        & \sbest{0.010} & \best{\textbf{0.007}} & \best{\textbf{0.032}} \\
        & \makecell[c]{Re10K~\cite{zhou2018stereo}}
        & \twopf{0.383} & \twopf{0.776} & \twopf{1.819}
        & \twopf{0.350} & \twopf{0.710} & \twopf{1.862}
        & \tbest{0.291} & \tbest{0.216} & \tbest{0.707}
        & \best{\textbf{0.102}} & \sbest{0.053} & \sbest{0.102}
        & \sbest{0.115} & \best{\textbf{0.052}} & \best{\textbf{0.086}} \\
        & Sintel~\cite{butler2012sintel}
        & \twopf{0.545} & \twopf{1.091} & \twopf{1.791}
        & \twopf{0.796} & \twopf{1.591} & \twopf{1.534}
        & \tbest{0.123} & \tbest{0.100} & \tbest{0.931}
        & \best{\textbf{0.037}} & \sbest{0.029} & \sbest{0.167}
        & \sbest{0.045} & \best{\textbf{0.025}} & \best{\textbf{0.099}} \\
        \cmptaskdivider

        \multirow[c]{3}{=}[-0.25ex]{\centering\makecell[c]{\textbf{3D Track}\\[1.2pt]
            EPE\(\mathord{\downarrow}\)\cmpmetricslash
            \(\delta^{3\mathrm{D}}_{.05}\mathord{\uparrow}\)\cmpmetricslash%
            \(\delta^{3\mathrm{D}}_{.10}\mathord{\uparrow}\)}}
        & Panoptic Studio~\cite{joo2019panoptic}
        & 0.048 & 0.77 & 0.93
        & \tbest{0.041} & \sbest{0.80} & \tbest{0.95}
        & 0.061 & 0.56 & 0.91
        & \sbest{0.038} & \tbest{0.78} & \best{\textbf{0.97}}
        & \best{\textbf{0.034}} & \best{\textbf{0.88}} & \best{\textbf{0.97}} \\
        & \makecell[c]{Aria Digital Twin~\cite{pan2023aria}}
        & 0.342 & 0.06 & 0.25
        & \tbest{0.290} & 0.10 & 0.35
        & 0.292 & \tbest{0.33} & \tbest{0.53}
        & \sbest{0.207} & \best{\textbf{0.48}} & \sbest{0.69}
        & \best{\textbf{0.206}} & \sbest{0.40} & \best{\textbf{0.73}} \\
        & Stereo4D~\cite{jin2025stereo4d}
        & \sbest{0.132} & \tbest{0.49} & \tbest{0.69}
        & \best{\textbf{0.122}} & \sbest{0.50} & \sbest{0.70}
        & 0.172 & 0.37 & 0.65
        & 0.165 & 0.35 & 0.65
        & \tbest{0.133} & \best{\textbf{0.55}} & \best{\textbf{0.76}} \\
        \specialrule{\heavyrulewidth}{\cmptaskrulegap}{0pt}
    \end{tabularx}
    \vspace{-6pt}
\end{table*}

\noindent\textbf{Necessity of CVS-guided deblurring.}
As shown in~\Cref{tab:comparison_all} and~\Cref{fig:comparison_main}, RGB-only baselines (UFO-4D and BiM-VFI) struggle because severe exposure blur destroys high-frequency details and motion cues.
In contrast, synchronized CVS differential streams ($\mathcal{TD}$/$\mathcal{SD}$) provide the missing intra-exposure motion cues to deblur these observations.
Comparing baselines with identical backends isolates this effect. Adding STD-Deblur to UFO-4D restores sharp endpoints and improves both NVS and depth, while replacing BiM-VFI with IGFNet produces consistent gains across all tasks.
Our joint model directly utilizes these differential signals to recover sharp appearances during the exposure time without dedicated pre-deblurring stages.

\noindent\textbf{Necessity of temporally dense CVS observations.}
The two-frame baseline STD-Deblur+UFO-4D shows strong depth and camera metrics on Stereo4D, but its evaluation is restricted to the two decoded endpoints.
Dense methods must instead predict all 13 timestamps, making the evaluation considerably more challenging.
Despite this harder setting, our framework maintains accurate predictions across all dense intermediate frames rather than drifting away from the endpoints.
Qualitatively, without intermediate $\mathcal{SD}$ guidance, two-frame methods exhibit noticeable motion misalignments at interpolated timestamps (see~\Cref{fig:comparison_main}).

\noindent\textbf{Ours versus multi-stage reconstruction.}
The pipeline combining IGFNet, VGGT-$\Omega$, and MoVieS is the closest baseline to our method, as both reconstruct intermediate timestamps using the same differential measurements as input.
However, this baseline converts CVS signals into intermediate RGB videos before estimating cameras and 4D representations with separate models, leading to accumulated errors across stages.
As illustrated in~\Cref{fig:comparison_main}, these cascaded errors result in blurred depth boundaries and less distinct motion fields.
Moreover, the multi-stage baseline exhibits noticeable camera intrinsic jitter across video frames (refer to the supplementary video).
In contrast, our method directly decodes the complementary measurements under unified 4D supervision, yielding temporally stable camera intrinsics, cleaner geometry, and better view synthesis.

\begin{figure}[t]
    \centering
    \includegraphics[width=\linewidth]{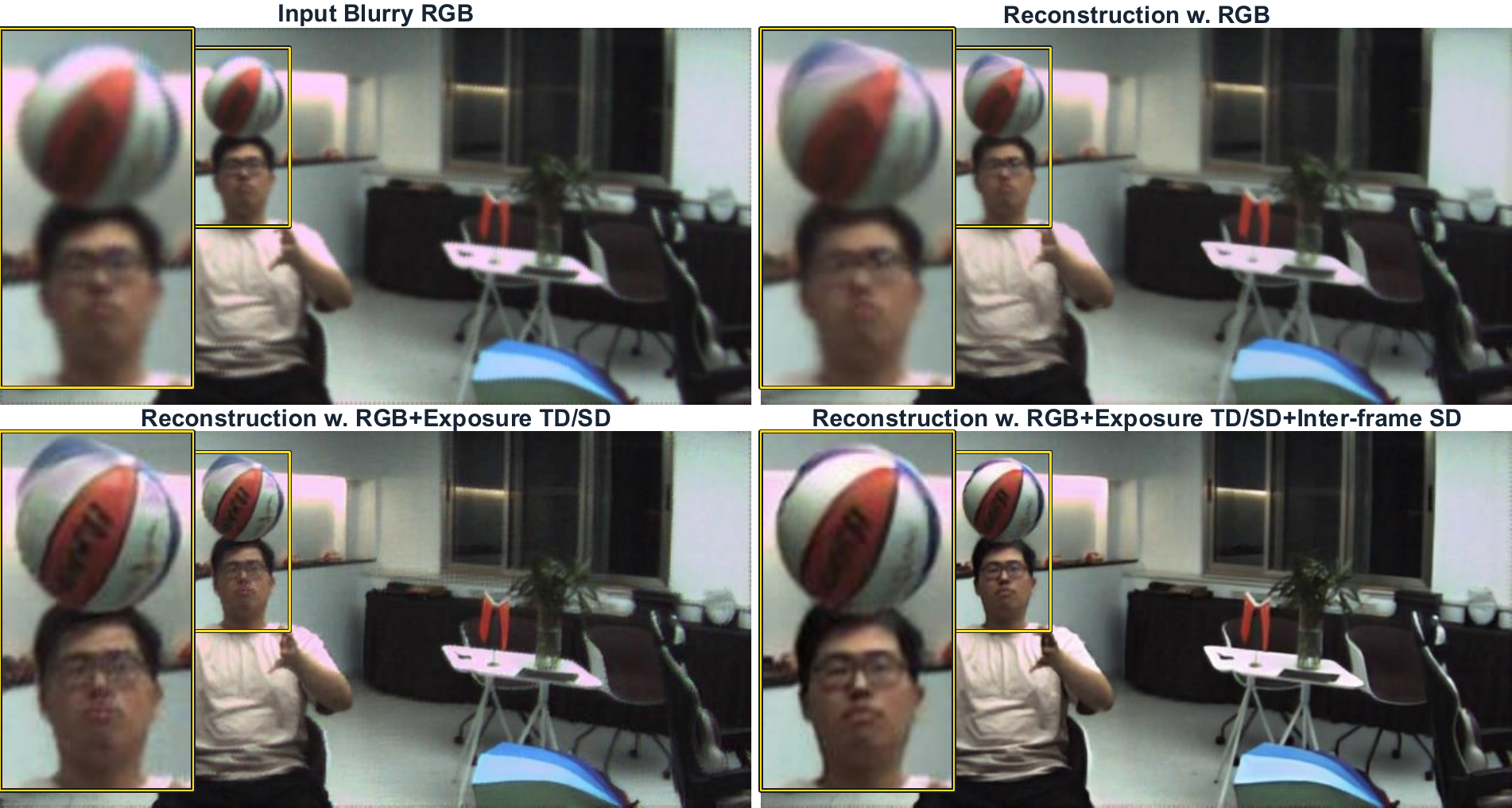}
    \vspace{-17pt}
    \caption{\textbf{Qualitative ablation of CVS sensor measurements.}}
    \label{fig:ablation_modalities}
    \vspace{-12pt}
\end{figure}

We further report quantitative comparisons of depth and camera pose estimation on real-world CVS captures in~\Cref{tab:real_cvs_depth} and~\Cref{tab:real_cvs_pose} of the supplementary material, where our method achieves the best performance across all metrics.

\subsection{Ablation Studies}
\label{sec:ablations}
\begin{table*}[t]
    \centering
    \caption{\textbf{Quantitative ablation at low resolution.}
    Colored cells mark the \ranklabel{color1}{1st}, \ranklabel{color2}{2nd},
    and \ranklabel{color3}{3rd} result for each metric.
    Parentheses indicate methods that output depth and camera poses only at the RGB endpoints.
    }
    \label{tab:ablation_modalities}
    \vspace{-2pt}
    \scriptsize
    \setlength{\tabcolsep}{0.65pt}
    \renewcommand{\arraystretch}{1.10}
    \begin{tabularx}{\linewidth}{@{}
        >{\centering\arraybackslash}p{0.035\linewidth}
        >{\centering\arraybackslash}p{0.07\linewidth}
        >{\centering\arraybackslash}p{0.07\linewidth}
        >{\centering\arraybackslash}p{0.06\linewidth}
        *{12}{Y}@{}}
        \toprule
        \multicolumn{4}{c}{\textbf{Configuration}}
        & \multicolumn{3}{c}{\makecell[c]{\textbf{NVS}\\RE10K~\cite{zhou2018stereo}}}
        & \multicolumn{3}{c}{\makecell[c]{\textbf{Depth}\\Bonn~\cite{palazzolo2019refusion}}}
        & \multicolumn{3}{c}{\makecell[c]{\textbf{Camera}\\Sintel~\cite{butler2012sintel}}}
        & \multicolumn{3}{c}{\makecell[c]{\textbf{3D Track}\\Aria DT~\cite{pan2023aria}}} \\
        \cmidrule(lr){1-4}\cmidrule(lr){5-7}\cmidrule(lr){8-10}
        \cmidrule(lr){11-13}\cmidrule(l){14-16}
        RGB & \makecell[c]{Exposure\\$\mathcal{TD}/\mathcal{SD}$}
        & \makecell[c]{Inter-frame\\$\mathcal{SD}$}
        & \makecell[c]{Unlabeled\\training}
        & PSNR$\uparrow$ & SSIM$\uparrow$ & LPIPS$\downarrow$
        & AbsRel$\downarrow$ & $\delta_1\uparrow$ & $\delta_2\uparrow$
        & ATE$\downarrow$ & RPE$_t\downarrow$ & RPE$_r\downarrow$
        & EPE$\downarrow$ & $\delta^{3\mathrm D}_{.05}\uparrow$
        & $\delta^{3\mathrm D}_{.10}\uparrow$ \\
        \midrule
        $\checkmark$ & & &
        & 23.89 & 0.789 & 0.110
        & (0.052) & \tbest{(0.972)} & (0.991)
        & (0.568) & (1.132) & (1.774)
        & 0.273 & 0.071 & 0.404 \\
        $\checkmark$ & $\checkmark$ & &
        & \tbest{24.39} & \tbest{0.812} & \tbest{0.079}
        & \tbest{(0.051)} & \tbest{(0.972)} & \tbest{(0.992)}
        & \tbest{(0.231)} & \tbest{(0.461)} & \tbest{(1.751)}
        & \tbest{0.252} & \tbest{0.111} & \tbest{0.546} \\
        $\checkmark$ & $\checkmark$ & $\checkmark$ &
        & \best{\textbf{26.17}} & \best{\textbf{0.860}} & \sbest{0.069}
        & \sbest{0.044} & \sbest{0.980} & \sbest{0.994}
        & \sbest{0.162} & \sbest{0.059} & \sbest{0.186}
        & \sbest{0.228} & \sbest{0.170} & \sbest{0.565} \\
        $\checkmark$ & $\checkmark$ & $\checkmark$ & $\checkmark$
        & \sbest{26.11} & \sbest{0.857} & \best{\textbf{0.069}}
        & \best{\textbf{0.043}} & \best{\textbf{0.983}} & \best{\textbf{0.995}}
        & \best{\textbf{0.073}} & \best{\textbf{0.046}} & \best{\textbf{0.151}}
        & \best{\textbf{0.206}} & \best{\textbf{0.370}} & \best{\textbf{0.721}} \\
        \bottomrule
    \end{tabularx}
    \vspace{-12pt}
\end{table*}
Our ablation examines whether complementary CVS measurements resolve the two challenges identified in~\Cref{sec:intro}, where two blurry RGB frames alone provide insufficient constraints for recovering either sharp states at the exposure centers, due to motion and camera blur, or the continuous dynamics between them, due to large inter-frame displacement. Starting from an RGB-only baseline, we build the full model step by step, keeping all previous inputs at each stage: (i) we add exposure-center $\mathcal{SD}$ and exposure-time $\mathcal{TD}$ to recover reliable endpoint states; (ii) we further add high-rate inter-frame $\mathcal{SD}$ to reconstruct the intermediate frames; and (iii) we retain the full sensing configuration and train the model on labeled and unlabeled videos to improve out-of-distribution generalization. The RGB-only and exposure-assisted variants reconstruct two source states, whereas adding inter-frame $\mathcal{SD}$ reconstructs 13 timestamp-specific states. The qualitative unlabeled-data ablation is evaluated at the high-resolution pixel budget.

\noindent\textbf{{Intra-exposure $\bm{\mathcal{TD}}/\bm{\mathcal{SD}}$ improves deblurring.}} \Cref{tab:ablation_modalities} compares variants with and without exposure signals. With only blurry RGB inputs, recovering sharp scene states directly from exposure-integrated observations is highly ill-posed. Adding exposure-center $\mathcal{SD}$ and exposure-time $\mathcal{TD}$ improves performance across NVS, depth, camera pose, and 3D tracking by providing the intra-exposure structure and motion cues to recover these states. Qualitatively, it sharpens the moving ball and reveals details that remain blurred in the RGB-only reconstruction. (See Figure~\ref{fig:ablation_modalities}.)

\noindent\textbf{Inter-frame $\bm{\mathcal{SD}}$ improves interpolation.}
After the intra-exposure CVS signals recover sharp endpoints, we still need to infer how geometry and motion evolve between them.
Without inter-frame \(\mathcal{SD}\), the model interpolates between the two endpoint scene states without constraints at intermediate timestamps, while high-rate \(\mathcal{SD}\) provides structural cues at middle timestamps.
Adding inter-frame $\mathcal{SD}$ further improves NVS, depth, camera pose, and 3D tracking. These gains hold even though depth and camera pose are evaluated over the full sequence rather than only at the RGB endpoints, supporting the value of structural measurements between the observed frames. Figure~\ref{fig:ablation_modalities} shows clearer facial detail and object boundaries when using inter-frame $\mathcal{SD}$.

\begin{figure}[t]
    \centering
    \includegraphics[width=\linewidth]{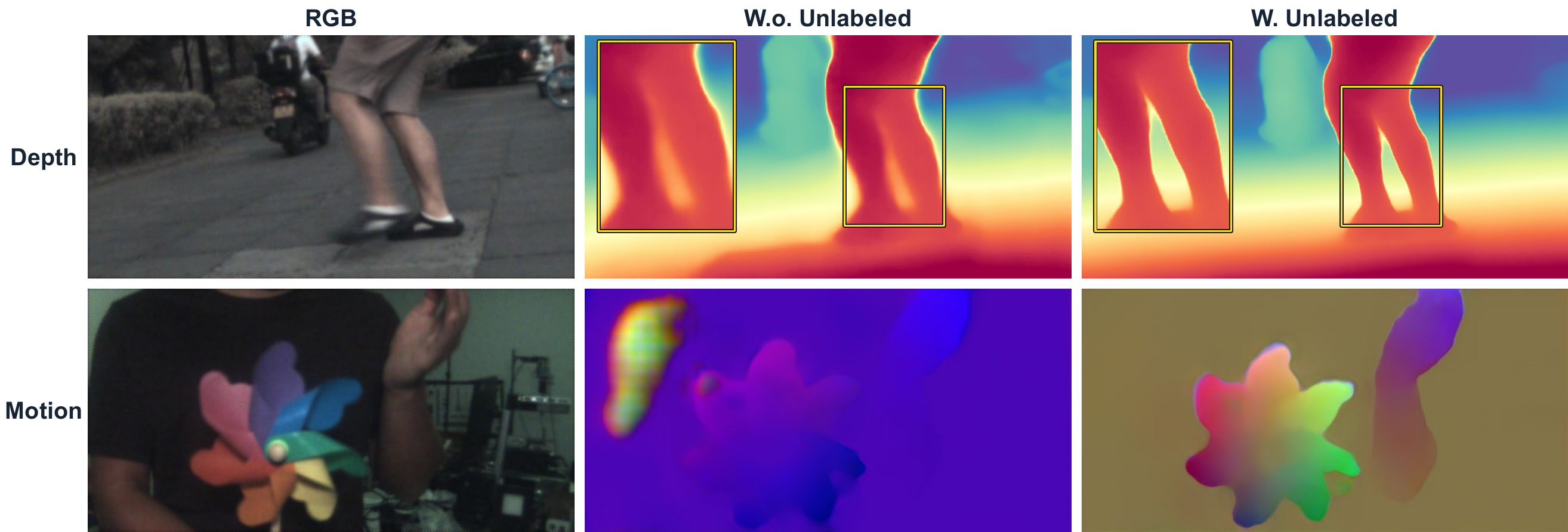}
    \vspace{-17pt}
    \caption{\textbf{Qualitative ablation of unlabeled training.}}
    \label{fig:ablation_unlabeled}
    \vspace{-16pt}
\end{figure}

\noindent\textbf{Effect of further training with unlabeled data.}
We evaluate further training with unlabeled videos using the two-stage strategy in~\Cref{sec:unlabeled_supervision}.
On standard benchmarks, unlabeled training yields no substantial quantitative change on NVS, yet brings clear gains in 3D tracking and camera pose.
Qualitatively, joint training substantially improves depth and motion fidelity on real CVS captures, as shown in~\Cref{fig:ablation_unlabeled}, reducing depth bleeding in fast-moving regions (\eg, legs) and suppressing spurious motion on regions that should remain static (\eg, the shoulder).

\section{Conclusion}
\label{sec:conclusion}

Severe motion blur and large inter-frame displacements challenge monocular 4D reconstruction in high-speed dynamic scenes. We introduce a feed-forward framework that combines CVS observations, \ie, blurry RGB frames and synchronized high-speed differential measurements, with pretrained 3D priors. By encoding complementary appearance, structure, and motion cues into temporally dense representations, our model jointly predicts camera parameters, depth, 3D point tracks, and dynamic 3D Gaussians. A two-stage training strategy incorporating labeled 3D data and large-scale videos without 3D annotations further improves generalization. Experiments on standard benchmarks and real-world CVS captures demonstrate superior reconstruction performance over competing pipelines.

\textbf{Limitations.} As a deterministic regression model rather than a generative model, our framework relies strictly on input content and cannot hallucinate unseen regions.
Moreover, our pipeline operates on frame pairs, and extending the framework to long sequences by leveraging test-time training~\cite{sun2020test,sun2024learning}, as demonstrated in recent 3D reconstruction advances~\cite{elflein2026vggt3, chen2026ttt3r}, is an exciting future direction.

{
    \small
    \bibliographystyle{ieeenat_fullname}
    \bibliography{main}
}

\clearpage
\setcounter{page}{1}
\maketitlesupplementary
\appendix

\section{Datasets}
\label{sec:full_datasets}

\Cref{tab:full_datasets} summarizes the datasets and annotations used in
this work. We apply supervised losses according to annotation availability
and use teacher-based supervision for the four unlabeled video datasets,
as described in~\Cref{sec:unlabeled_supervision}.

\begin{table*}[t]
    \centering
    \caption{\textbf{Datasets and annotations used in this work.}
    A checkmark indicates an annotation used by our training or evaluation
    pipeline; a dash indicates that it is not used. Camera annotations include
    intrinsics and poses. The table describes our processed data, not all
    annotations in the original releases. $\checkmark^{\dagger}$ denotes
    offline VDA~\cite{Chen_2025_CVPR} pseudo-depth for RealCam-Vid. Online teacher predictions for
    unlabeled videos are not counted as dataset annotations.}
    \label{tab:full_datasets}
    \small
    \setlength{\tabcolsep}{5pt}
    \renewcommand{\arraystretch}{1.12}
    \begin{tabularx}{\textwidth}{@{}l l c c c X@{}}
        \toprule
        \textbf{Dataset} & \textbf{Source} & \textbf{Cameras}
        & \textbf{Depth} & \textbf{3D tracks} & \textbf{Use} \\
        \midrule
        \multicolumn{6}{@{}l}{\textit{Labeled training datasets}} \\
        TartanAir~\cite{wang2020tartanair} & Synthetic & $\checkmark$ & $\checkmark$ & -- & Training \\
        Dynamic Replica~\cite{karaev2023dynamicstereo} & Synthetic & $\checkmark$ & $\checkmark$ & $\checkmark$ & Training \\
        PointOdyssey~\cite{zheng2023pointodyssey} & Synthetic & $\checkmark$ & $\checkmark$ & $\checkmark$ & Training \\
        Spring~\cite{mehl2023spring} & Synthetic & $\checkmark$ & $\checkmark$ & -- & Training \\
        Virtual KITTI 2~\cite{cabon2020vkitti2} & Synthetic & $\checkmark$ & $\checkmark$ & -- & Training \\
        Stereo4D~\cite{jin2025stereo4d} & Real & $\checkmark$ & $\checkmark$ & $\checkmark$ & Training \\
        RealCam-Vid~\cite{zheng2025realcam} & Real & $\checkmark$ & $\checkmark^{\dagger}$ & -- & Training \\
        High-frame-rate Kubric (ours)~\cite{greff2022kubric} & Synthetic & $\checkmark$ & $\checkmark$ & $\checkmark$ & Training \\
        \midrule
        \multicolumn{6}{@{}l}{\textit{Training videos used without 3D annotations}} \\
        OpenVid-1M~\cite{nan2025openvid} & Real & -- & -- & -- & Joint training \\
        SportsSloMo~\cite{chen2023sportsslomo} & Real & -- & -- & -- & Joint training; qualitative \\
        Ego4D~\cite{grauman2022ego4d} & Real & -- & -- & -- & Joint training \\
        SloMo-44K~\cite{wu2026seeingfastslowlearning} & Real & -- & -- & -- & Joint training; qualitative \\
        \midrule
        \multicolumn{6}{@{}l}{\textit{Additional evaluation datasets and captures}} \\
        RealEstate10K~\cite{zhou2018stereo} (test split) & Real & $\checkmark$ & -- & -- & NVS, camera pose \\
        Stereo4D~\cite{jin2025stereo4d} (test split) & Real & $\checkmark$ & $\checkmark$ & $\checkmark$ & NVS, depth, camera pose, 3D tracking \\
        Bonn~\cite{palazzolo2019refusion} & Real & $\checkmark$ & $\checkmark$ & -- & Depth \\
        Sintel~\cite{butler2012sintel} & Synthetic & $\checkmark$ & $\checkmark$ & -- & Depth, camera pose \\
        Panoptic Studio~\cite{joo2019panoptic} & Real & $\checkmark$ & -- & $\checkmark$ & 3D tracking \\
        Aria Digital Twin~\cite{pan2023aria} & Real & $\checkmark$ & -- & $\checkmark$ & 3D tracking \\
        Real CVS captures~\cite{yang2024vision} & Real & -- & -- & -- & Qualitative \\
        CVS motion-capture recordings~\cite{lin2025csvo} & Real & $\checkmark$ & -- & -- & Camera pose (\Cref{sec:real_cvs_pose}) \\
        CVS--RealSense captures & Real & -- & $\checkmark$ & -- & Endpoint depth (\Cref{sec:real_cvs_depth}) \\
        \bottomrule
    \end{tabularx}
\end{table*}

We newly render Kubric~\cite{greff2022kubric} at $512\times512$ and higher FPS, which provides temporally dense RGB
frames together with camera, depth, and 3D-track annotations.

\section{Comparison with Endpoint-Only Evaluation}
\label{sec:comparison_endpoints_2f}

\Cref{tab:comparison_endpoints_2f} supplements the main comparison in
\Cref{tab:comparison_all} by evaluating UFO-4D, STD-Deblur + UFO-4D, and
Ours at the same two RGB endpoints.

These results are broadly consistent with the trends in the main comparison where ours generally outperforms UFO-4D and STD-Deblur + UFO-4D in depth and camera estimation, with the overall advantage retained under the shared endpoint-only evaluation protocol.

\begin{table*}[t]
    \centering
    \caption{\textbf{Endpoint-only comparison supplementing the main table.} Backgrounds indicate the
    \ranklabel{color1}{1st}, \ranklabel{color2}{2nd}, and
    \ranklabel{color3}{3rd} values among these methods.}
    \label{tab:comparison_endpoints_2f}
    \small
    \setlength{\tabcolsep}{2.5pt}
    \renewcommand{\arraystretch}{1.12}
    \begin{tabularx}{0.72\linewidth}{@{}lll*{3}{Y}@{}}
        \toprule
        Task & Dataset & Metric & UFO-4D~\cite{hur2026ufo4d} & \makecell[c]{STD-Deblur~\cite{meng2026spatio}\\+ UFO-4D~\cite{hur2026ufo4d}} & Ours \\
        \midrule
        Depth & Bonn~\cite{palazzolo2019refusion} & AbsRel$\downarrow$ & \tbest{(0.071)} & \sbest{(0.045)} & \best{\textbf{(0.039)}} \\
         &  & $\delta_1\uparrow$ & \tbest{(0.938)} & \sbest{(0.975)} & \best{\textbf{(0.987)}} \\
         &  & $\delta_2\uparrow$ & \tbest{(0.976)} & \sbest{(0.991)} & \best{\textbf{(0.996)}} \\
        \midrule
        Depth & Stereo4D~\cite{jin2025stereo4d} & AbsRel$\downarrow$ & \sbest{(0.117)} & \best{\textbf{(0.097)}} & \best{\textbf{(0.097)}} \\
         &  & $\delta_1\uparrow$ & \tbest{(0.869)} & \best{\textbf{(0.896)}} & \sbest{(0.893)} \\
         &  & $\delta_2\uparrow$ & \tbest{(0.958)} & \best{\textbf{(0.973)}} & \sbest{(0.969)} \\
        \midrule
        Depth & Sintel~\cite{butler2012sintel} & AbsRel$\downarrow$ & \tbest{(4.559)} & \sbest{(4.277)} & \best{\textbf{(0.497)}} \\
         &  & $\delta_1\uparrow$ & \tbest{(0.573)} & \sbest{(0.590)} & \best{\textbf{(0.741)}} \\
         &  & $\delta_2\uparrow$ & \tbest{(0.726)} & \sbest{(0.757)} & \best{\textbf{(0.852)}} \\
        \midrule
        Camera & Stereo4D~\cite{jin2025stereo4d} & ATE$\downarrow$ & \sbest{(0.013)} & \best{\textbf{(0.009)}} & \best{\textbf{(0.009)}} \\
         &  & RPE$_t\downarrow$ & \tbest{(0.026)} & \best{\textbf{(0.018)}} & \sbest{(0.019)} \\
         &  & RPE$_r\downarrow$ & \tbest{(0.159)} & \sbest{(0.120)} & \best{\textbf{(0.107)}} \\
        \midrule
        Camera & Re10K~\cite{zhou2018stereo} & ATE$\downarrow$ & \tbest{(0.382)} & \sbest{(0.351)} & \best{\textbf{(0.134)}} \\
         &  & RPE$_t\downarrow$ & \tbest{(0.776)} & \sbest{(0.712)} & \best{\textbf{(0.273)}} \\
         &  & RPE$_r\downarrow$ & \sbest{(1.823)} & \tbest{(1.868)} & \best{\textbf{(0.417)}} \\
        \midrule
        Camera & Sintel~\cite{butler2012sintel} & ATE$\downarrow$ & \sbest{(0.545)} & \tbest{(0.796)} & \best{\textbf{(0.053)}} \\
         &  & RPE$_t\downarrow$ & \sbest{(1.091)} & \tbest{(1.591)} & \best{\textbf{(0.103)}} \\
         &  & RPE$_r\downarrow$ & \tbest{(1.791)} & \sbest{(1.534)} & \best{\textbf{(0.594)}} \\
        \bottomrule
    \end{tabularx}
\end{table*}

\section{Sensor Noise Simulation}
\label{sec:sensor_noise}

\begin{figure}[t]
    \centering
    \includegraphics[width=\linewidth]{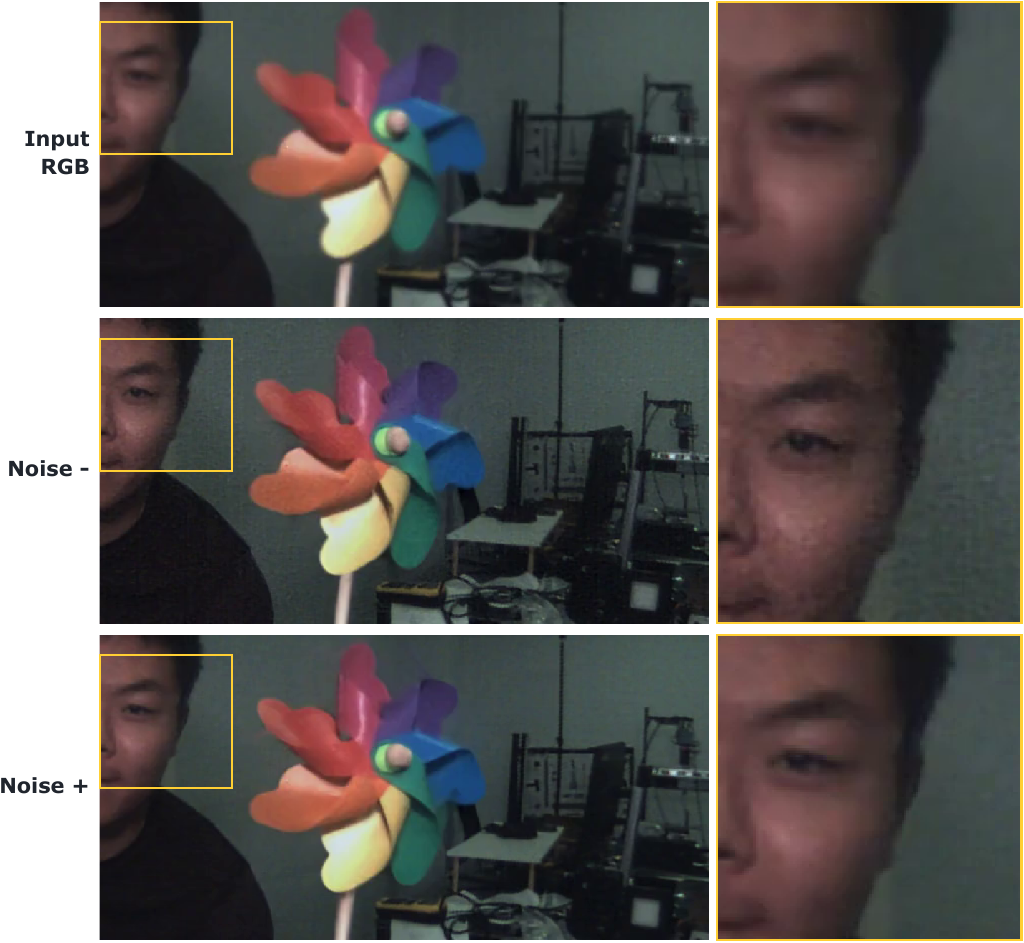}
    \caption{\textbf{Effect of sensor noise simulation on a real CVS capture.}
    The top row shows the blurry RGB input. The middle and bottom rows show
    reconstructions obtained without and with sensor noise simulation during
    training, respectively. Yellow boxes indicate the facial regions enlarged
    on the right.}
    \label{fig:sensor_noise}
\end{figure}

This section describes the noise simulation used in~\Cref{sec:dataset_curation}. We augment the temporal measurements
$\mathcal{T}^{\mathrm{exp}}_m$ and spatial measurements $\mathcal{S}$ to
approximate the persistent spatial bias and temporal fluctuations observed
in real CVS captures. These perturbations reduce the mismatch between
measurements synthesized from RGB videos and those recorded by the sensor.

We first vary the grayscale response used to simulate the incident intensity
$I$. For each sequence, we independently perturb the RGB mixing weights
$(0.299,0.587,0.114)$ with uniform offsets between $-0.08$ and $0.08$.
We clamp the perturbed weights to a minimum of $10^{-6}$ and normalize them
to sum to one. We then multiply the grayscale intensities by a gain sampled
uniformly from $[0.78,0.88]$. Both the weights and the gain remain fixed
throughout the sequence. From these intensities, we compute and quantize
$\mathcal{TD}$ and the two diagonal channels of $\mathcal{SD}$ as described
in the main text, then divide the digital measurements by $128$.

We add a fixed spatial component and a random temporal component to the
normalized measurements. Using the notation of~\Cref{eq:cvs_input}, the
augmented inputs are
\begin{equation}
\begin{aligned}
    \widetilde{\mathbf{T}}_{m,k}^{\mathrm{exp}}
    &= \mathbf{T}_{m,k}^{\mathrm{exp}}
       + \mathbf{F}^{\mathrm{TD}} + \mathbf{R}_{m,k}^{\mathrm{TD}}, \\
    \widetilde{\mathbf{S}}_n
    &= \mathbf{S}_n
       + \mathbf{F}^{\mathrm{SD}} + \mathbf{R}_n^{\mathrm{SD}}.
\end{aligned}
\end{equation}
Here, $\mathbf{F}$ denotes a noise map that remains fixed across time,
while $\mathbf{R}$ is sampled independently at each timestamp. Each
component is enabled with probability $0.9$ per sequence and is otherwise
set to zero. For $\mathbf{F}^{\mathrm{TD}}$, we sample each pixel from a
Gaussian distribution with mean $0.023$ and standard deviation $0.008$.
For $\mathbf{F}^{\mathrm{SD}}$, we independently sample the two channels
from a Gaussian distribution with zero mean and standard deviation $0.006$.
These maps approximate persistent readout bias.

For the random component, we draw two independent Poisson samples with
rate $4$ at every pixel, channel, and timestamp. Their difference follows
a symmetric Skellam distribution. We scale this difference by
$0.016/\sqrt{8}$ so that each entry of $\mathbf{R}$ has zero mean and
standard deviation $0.016$. This provides an approximation to temporal
sensor fluctuations with a fixed variance that does not depend on $I$.

\Cref{fig:sensor_noise} illustrates the effect on a real CVS capture.
Without noise simulation during training, the reconstructed face contains
visible granular artifacts. Training with these perturbations produces a
cleaner facial region, suggesting that the model is less likely to interpret
sensor fluctuations as scene detail.

\section{Depth Estimation on Real CVS Captures}
\label{sec:real_cvs_depth}

\noindent\textbf{Sensor measurements and alignment.}
To evaluate depth estimation on real-world captures, we use recordings comprising CVS observations and corresponding RealSense D455 depth measurements. We use hardware triggering to temporally synchronize the CVS RGB and RealSense streams while preserving RGB–depth frame associations. For spatial alignment, we project the RealSense depth maps into the CVS image coordinates using the existing calibration.

We apply per-clip scale alignment by computing the median reference-to-predicted depth ratio over valid pixels at each frame, then taking the median of these two values as a shared scale factor for the clip. No additive shift is fitted.
We report absolute relative error (AbsRel) and threshold accuracies $\delta_1$ and $\delta_2$, where $\delta_k$ measures the fraction of valid pixels satisfying $\max(\hat D/D_{\mathrm{ref}},D_{\mathrm{ref}}/\hat D)<1.25^k$, with $\hat D$ denoting the scale-aligned prediction. Metrics are averaged over the two endpoints of each clip, then within each recording, and finally equally across the 6 recordings. All five methods are evaluated on all 180 valid clips. As shown in~\Cref{tab:real_cvs_depth}, our method achieves the best performance across all three metrics.

\begin{table*}[t]
    \centering
    \caption{\textbf{Depth estimation on real CVS captures.}
    All methods follow the same scale estimation and endpoint evaluation protocol,
    with equal weighting across six selected recordings comprising 180 clips.
    Best results are bold.}
    \label{tab:real_cvs_depth}
    \small
    \setlength{\tabcolsep}{8pt}
    \begin{tabular}{lrrr}
        \toprule
        Method & AbsRel$\downarrow$ & $\delta_1\uparrow$ & $\delta_2\uparrow$ \\
        \midrule
        UFO-4D~\cite{hur2026ufo4d} (blurry RGB) & 0.3427 & 0.6883 & 0.8537 \\
        STD-Deblur~\cite{meng2026spatio} + UFO-4D~\cite{hur2026ufo4d} & 0.3258 & 0.7090 & 0.8696 \\
        BiM-VFI~\cite{seo2024bimvfidirectionalmotionfieldguided} + VGGT-$\Omega$~\cite{Wang_2026_CVPR} + MoVieS~\cite{lin2026movies} & 0.5696 & 0.3981 & 0.6882 \\
        IGFNet~\cite{lin2026brain} + VGGT-$\Omega$~\cite{Wang_2026_CVPR} + MoVieS~\cite{lin2026movies} & 0.4219 & 0.6259 & 0.8045 \\
        Ours & \textbf{0.2808} & \textbf{0.7357} & \textbf{0.8914} \\
        \bottomrule
    \end{tabular}
\end{table*}

\section{Camera Pose Estimation on Real CVS Captures}
\label{sec:real_cvs_pose}

\noindent\textbf{Capture setup and motion-capture reference.}
We evaluate camera motion on real recordings from the CVS dataset introduced by CSVO~\cite{lin2025csvo}, which provides ground-truth camera poses captured using a motion capture system.

We randomly sample 150 clips from 15 recordings, with ten clips per recording. Each clip contains two adjacent RGB frames and the associated $\mathcal{TD}$/$\mathcal{SD}$ measurements.
We compare only baselines that follow the same dense temporal evaluation protocol as our method. The modalities used by each pipeline remain as specified in the main text.

For each method and clip, let $\hat{\mathbf p}_k$ and $\mathbf p_k$ denote predicted camera centers and reference ground-truth camera poses.
We jointly fit one rotation $\mathbf Q\in\mathrm{SO}(3)$, positive scale $s$, and translation $\mathbf b$ using the position-based Umeyama solution:
\begin{equation}
    \min_{s>0,\,\mathbf Q,\,\mathbf b}
    \sum_{k=0}^{12}\left\|\mathbf p_k-
    (s\mathbf Q\hat{\mathbf p}_k+\mathbf b)\right\|_2^2.
\end{equation}
The same transform is applied to all 13 poses:
$\widetilde{\mathbf p}_k=s\mathbf Q\hat{\mathbf p}_k+\mathbf b$ and
$\widetilde{\mathbf R}_k=\mathbf Q\hat{\mathbf R}_k$.
Reference orientations do not enter the fit. We report the root mean
squared position error (ATE) over the 13 aligned poses. For consecutive
poses, we form
$\mathbf E_k=(\mathbf T_k^{-1}\mathbf T_{k+1})^{-1}
(\widetilde{\mathbf T}_k^{-1}\widetilde{\mathbf T}_{k+1})$,
where $\mathbf T_k$ is the reference rigid-body pose and
$\widetilde{\mathbf T}_k$ is the aligned prediction. RPE$_t$ and RPE$_r$
are the RMSEs of the translation norm and rotation angle of
$\mathbf E_k$, respectively, over the 12 adjacent pairs.
Clip-level RMSEs are averaged within each recording and then equally
across the 15 recordings.

\begin{table*}[t]
    \centering
    \caption{\textbf{Camera pose estimation on real CVS captures.}}
    \label{tab:real_cvs_pose}
    \small
    \setlength{\tabcolsep}{8pt}
    \begin{tabular}{lccc}
        \toprule
        Method & ATE (cm)$\downarrow$ & RPE$_t$ (cm)$\downarrow$ & RPE$_r$ ($^\circ$)$\downarrow$ \\
        \midrule
        BiM-VFI~\cite{seo2024bimvfidirectionalmotionfieldguided} + VGGT-$\Omega$~\cite{Wang_2026_CVPR} + MoVieS~\cite{lin2026movies} & 0.1663 & 0.1750 & 0.2216 \\
        IGFNet~\cite{lin2026brain} + VGGT-$\Omega$~\cite{Wang_2026_CVPR} + MoVieS~\cite{lin2026movies} & 0.1421 & 0.1900 & 0.2218 \\
        Ours & \textbf{0.0734} & \textbf{0.1530} & \textbf{0.2154} \\
        \bottomrule
    \end{tabular}
\end{table*}

As shown in~\Cref{tab:real_cvs_pose}, our method obtains the lowest ATE, relative translation error, and relative rotation error under this shared protocol.

\section{Inference Speed}
\label{sec:inference_speed}
\begin{table*}[t]
    \centering
    \caption{\textbf{Inference speed on nine real CVS clips.}
    Times are reported as the mean $\pm$ standard deviation
    across the nine clip means. States denotes the number of decoded temporal
    states. Time per state is the complete pipeline time divided by the number
    of decoded states. Every pipeline renders images at 13 timestamps.}
    \label{tab:inference_speed}
    \small
    \setlength{\tabcolsep}{10pt}
    \begin{tabular}{lcrr}
        \toprule
        Method & States & Time / clip (s) & Time / state (ms) \\
        \midrule
        UFO 4D~\cite{hur2026ufo4d} & 2 & $0.28 \pm 0.01$ & $142.12 \pm 4.67$ \\
        STD Deblur~\cite{meng2026spatio} + UFO 4D~\cite{hur2026ufo4d} & 2 & $0.41 \pm 0.05$ & $202.95 \pm 24.68$ \\
        BiM VFI~\cite{seo2024bimvfidirectionalmotionfieldguided} + VGGT $\Omega$~\cite{Wang_2026_CVPR} + MoVieS~\cite{lin2026movies}
        & 13 & $4.18 \pm 0.04$ & $321.40 \pm 2.88$ \\
        IGFNet~\cite{lin2026brain} + VGGT $\Omega$~\cite{Wang_2026_CVPR} + MoVieS~\cite{lin2026movies}
        & 13 & $4.97 \pm 0.02$ & $381.93 \pm 1.45$ \\
        Ours & 13 & $1.62 \pm 0.02$ & $\mathbf{124.47 \pm 1.32}$ \\
        \bottomrule
    \end{tabular}
\end{table*}

We benchmark our method and the four comparison pipelines on the nine real
CVS clips used for qualitative evaluation. All methods run on
the same NVIDIA GeForce RTX 4090 GPU. The sensor inputs have a resolution of $320\times640$.
We retain each implementation's configured internal resizing, numerical
precision, and runtime defaults. For each method and clip, we perform one
warmup execution followed by three timed executions with the models resident
in GPU memory. We first average the three measurements for each clip, then
compute the mean over the nine clips.

We measure the complete inference pipeline, including input preparation,
communication between components, camera estimation, 4D reconstruction,
rendering at all 13 timestamps, and output conversion. The multi-stage baselines
also include their deblurring or interpolation stages. Sensor data decoding, checkpoint loading, diagnostic
visualizations, and video encoding are excluded.

As shown in~\Cref{tab:inference_speed}, our method takes 1.618 seconds per
clip and is $2.58\times$ faster than the BiM VFI cascade and $3.07\times$
faster than the IGFNet cascade under these implementation settings. The two
endpoint baselines have lower latency, but decode only two temporal states.
Among the methods that decode all 13 states, our method provides the lowest
pipeline latency.
When normalized by the number of decoded temporal states, our method achieves
the lowest average inference time among all five methods at
$124.47 \pm 1.32$ ms per state.

\section*{LLM Usage Statement}
We used ChatGPT and Codex to assist with language polishing, grammar checking of the manuscript, writing the data preprocessing and postprocessing scripts, as well as code completion during implementation. The authors take full responsibility for the content of the paper and the correctness of the implementation.
Generative AI tools were not used to formulate hypotheses, design the method or experiments, or analyze or interpret results. We reviewed all AI-assisted edits to confirm that the revised text retained the original technical content, claims, and numerical results.

\end{document}